\documentclass[11pt]{article}
\usepackage[preprint]{acl}
\usepackage{times}
\usepackage{latexsym}
\usepackage[T1]{fontenc}
\usepackage[utf8]{inputenc}
\usepackage{microtype}
\usepackage{inconsolata}
\usepackage{graphicx}
\usepackage{subcaption}
\usepackage{xspace}
\usepackage{amsmath,amssymb}
\usepackage{booktabs,tabularx,array}
\usepackage{colortbl}
\usepackage{marvosym}
\usepackage{CJKutf8}

\pdfglyphtounicode{tfm:umvs/Letter}{2709}

\makeatletter
\newcommand{\hideinreview}[1]{\ifacl@anonymize\else#1\fi}
\makeatother

\newcommand{\ours}{MT-Marathon\xspace}
\newcommand{\zh}[1]{\begin{CJK}{UTF8}{gbsn}#1\end{CJK}}
\newcommand{\model}[1]{\textsc{#1}\xspace}
\newcommand{\harness}[1]{\texttt{#1}\xspace}
\newcommand{\openclaw}{\harness{OpenClaw}}
\newcommand{\claudecode}{\harness{Claude Code}}
\newcommand{\codex}{\harness{Codex}}

\newcommand{\basalt}{\model{Gemini 4 Argon}}
\newcommand{\jade}{\model{Gemini 4 Carbon}}
\newcommand{\garnet}{\model{Claude Opus 5.5}}
\newcommand{\cobalt}{\model{GPT 6.1 Sol}}
\newcommand{\jasper}{\model{GPT 6 Astra}}
\newcommand{\onyx}{\model{GLM-5.3}}

\newcommand{\topaz}{\model{Kimi K3.1 Pro}}
\newcommand{\obsidian}{\model{Claude Fable 5.1}}
\newcommand{\feldspar}{\model{Qwen4-Max}}
\newcommand{\dolomite}{\model{Claude Sonnet 5.5}}
\newcommand{\magnetite}{\model{Gemini 4 Hydrogen}}
\newcommand{\olivine}{\model{GPT 6.1 Terra}}
\newcommand{\mica}{\model{DeepSeek-V4.1-flash}}
\newcommand{\spinel}{\model{Muse Glimmer 30B}}
\newcommand{\galena}{\model{Qwen3.8-27B}}
\newcommand{\pyrite}{\model{Gemma-4-31B-it}}
\newcommand{\fluorite}{\model{Inkling 2 Mini}}

\title{\ours: Towards Benchmarking Long-Horizon Agentic Translation}

\author{%
  \textbf{Minghao Wu\textsuperscript{1}\thanks{Corresponding author:
    \texttt{minghao.wu@alibaba-inc.com}.}\quad
  Weixuan Wang\textsuperscript{2}\quad
  Yuchun Fan\textsuperscript{3}\quad
  Jiangnan Li\textsuperscript{4}\quad
  Ruize Gao\textsuperscript{1}}\\
  \textbf{Jialong Tang\textsuperscript{1}\quad
  Haoran Wei\textsuperscript{1}\quad
  Alexandra Birch\textsuperscript{5}\quad
  Baosong Yang\textsuperscript{1}}\\[0.5ex]
  \textsuperscript{1}Alibaba Token Hub, Alibaba Group\quad
  \textsuperscript{2}Ant International\\
  \textsuperscript{3}Northeastern University\quad
  \textsuperscript{4}Monash University\quad
  \textsuperscript{5}University of Edinburgh}

\begin{document}
\begin{NoHyper}
\renewcommand{\fnsymbol}[1]{\protect\Letter}
\maketitle
\end{NoHyper}
\begin{abstract}
Large language model agents must plan, use tools, and adapt to feedback
to complete tasks over long horizons.
Professional translation is a natural example of such a task, as
translators must keep related documents consistent through successive
revisions.
Yet conventional machine translation benchmarks focus on individual
texts, leaving open whether agents can reliably complete an entire
client assignment.
We introduce \ours{}, a benchmark for agentic translation over long
horizons. To our knowledge, it is the first to evaluate translation
agents on complete client assignments spanning multiple related
documents. Its 60 assignments cover five domains and both directions
between Chinese and English.
We derive scoring rubrics from client briefs and real source documents.
To validate the rubrics and reference translations, we combine automated
checks with review by bilingual experts.
Across two agent harnesses, the strongest of 17 models passes 92.7\% of
the rubrics on average, yet only 10.8\% of its submissions pass every rubric.
Most of the failures we examine stem from errors in the first draft.
When reviewing their translations, agents focus on form rather than
meaning and often overlook omissions and mistranslations.
\ours{} broadens the scope of machine translation research from how
well agents translate individual texts to how reliably they complete
client assignments~over long horizons.\hideinreview{\footnote{\ours{} code and dataset:\\
\url{https://github.com/Qwen-Multilingual/mt-marathon}}}
\end{abstract}

\begin{figure}[t]
\centering
\includegraphics[width=\columnwidth]{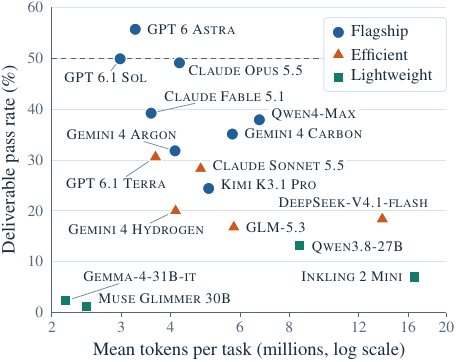}
\caption{A deliverable passes only if it satisfies all applicable rubrics.
All 17 models average more than two million tokens per task, yet only
\jasper{} achieves a deliverable pass rate above 50\%.}
\label{fig:tokens-dpr}
\end{figure}

\section{Introduction}

Large language model (LLM) agents are increasingly expected to complete
complex tasks over long horizons by planning intermediate steps, using
tools to carry them out, and adapting their actions in response to
feedback \citep{yao-etal-2023-react,DBLP:conf/iclr/JimenezYWYPPN24,DBLP:conf/nips/KwaWBDGHJKRABBD25}. A growing
number of benchmarks evaluate this capability in software development,
office work, scientific experimentation, and travel planning
\citep{kwa-etal-2025-measuring,NEURIPS2024_0b82662b,jansen-etal-2024-discoveryworld,xie-etal-2024-travelplanner}.
Professional translation workflows pose a similar challenge. They
span many interdependent steps, from reconciling sources to verifying
the final deliverables.

\begin{figure*}[t]
\centering
\includegraphics[width=\textwidth]{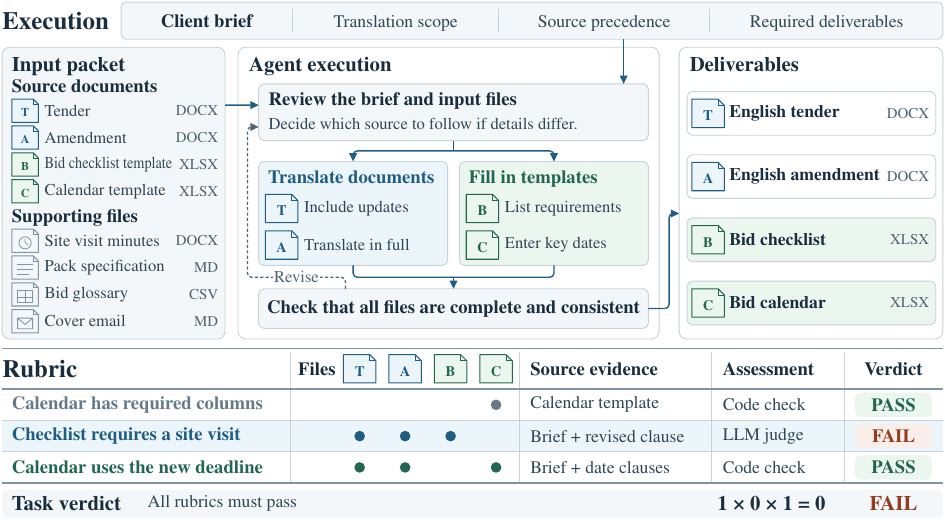}
\caption{
An illustrative example of a translation assignment in \ours{}.
Dots mark the files each rubric checks. Both calendar checks pass.}
\label{fig:task-files}
\end{figure*}

Professional translators often resolve conflicts between sources and
adapt wording for local readers, while a conventional machine
translation (MT) system takes a source text and returns its translation
\citep{papineni-etal-2002-bleu,wang-etal-2024-benchmarking}.
Conveying the source text's meaning is only one part of a professional
translation assignment.
Clients may request several related files alongside the translation.
Translators must keep facts and terminology consistent across these files.
In \autoref{fig:task-files}, for example, an amendment to a Chinese
tender sets a new deadline for bids. The new date must appear in the
English translations of both documents and in the bid calendar.
Such dependencies raise a broader question:
\emph{Can LLM agents reliably carry out a translation
assignment from start to finish?}

We address this question with \ours{}, a benchmark for agentic translation
over long horizons. To our knowledge, it is the first to evaluate translation
agents on complete client assignments with multiple related deliverables.
Its 60 assignments span five domains, with 30 in each direction between
Chinese and English. Each task pairs a client brief with materials adapted
from real documents. We derive rubrics from the brief and source materials
and prepare a reference submission that passes every check.
We check that the evaluator accepts valid alternatives and detects
deliberate errors. We calibrate task difficulty through trial runs.
Bilingual experts review potential errors that two frontier agents flag in
the rubrics and reference translations. We score each rubric separately.
A deliverable passes only if it satisfies all rubrics that apply to it.
A submission passes only if it satisfies every rubric in the task.

We evaluate 17 models on all 60 assignments with the \openclaw{}
and \claudecode{} harnesses. \jasper{} leads on all three measures.
On average, its submissions satisfy 92.7\% of the rubrics, yet only
55.7\% of the required deliverables pass (\autoref{fig:tokens-dpr}).
Just 10.8\% of its submissions pass every rubric
(\autoref{tab:main-results}). Across both translation directions and
harnesses, the eight flagship models meet format and length constraints
more reliably than they preserve source meaning. Of the 400 rubric
failures we sample across four models, 70\% stem from errors in the
first draft. These agents
make over ten times as many tool calls to check form as to check meaning.
Omissions and mistranslations often escape review (\autoref{sec:analysis}).
These findings suggest that progress in agentic translation requires more
than improvements in the quality of individual translations.
\ours{} provides a framework for studying how agents coordinate decisions,
preserve meaning, and maintain consistency across
an entire translation assignment.

\section{Related Work}
\label{sec:related-work}

\paragraph{Translation Evaluation.}
BLEU \citep{papineni-etal-2002-bleu} measures overlap with reference
translations, while COMET \citep{rei-etal-2020-comet} uses multilingual
representations to predict human judgments of translation quality.
To locate and classify errors, researchers use expert annotation,
trained error detectors, and LLM judges
\citep{freitag-etal-2021-experts,guerreiro-etal-2024-xcomet,kocmi-federmann-2023-gemba}.
The Last Translation Benchmark \citep{zouhar-etal-2026-last} pairs
translation challenges with handcrafted rules that test for specific
errors.

\paragraph{Agentic Translation.}
MAPS \citep{he-etal-2024-exploring} uses quality estimates to choose
among candidate translations. TEaR \citep{feng-etal-2025-tear} instead
asks the model to assess and revise its own draft. For longer texts,
DelTA \citep{wang-etal-2025-delta} tracks names and maintains bilingual
summaries to preserve context across sentences. In TransAgents
\citep{wu-etal-2024-transagents,wu-etal-2025-perhaps}, specialized
agents first prepare guidelines for a literary work, then translate,
localize, edit, and proofread the text.

\paragraph{Agent Benchmarks.}
Web, desktop, and enterprise tasks test how agents plan and use tools
over multiple steps
\citep{zhou-etal-2024-webarena,NEURIPS2024_5d413e48,NEURIPS2024_0b82662b,DBLP:conf/icml/PatilMYJSSG25}.
Terminal-Bench \citep{merrill-etal-2026-terminal} pairs tasks in isolated
containers with reference solutions and executable tests of the final
state. Agents' Last Exam \citep{sun-etal-2026-agents} evaluates
professional workflows by checking deliverables or intermediate
milestones against references supplied by domain experts.

\begin{figure*}[t]
\centering
\includegraphics[width=\textwidth]{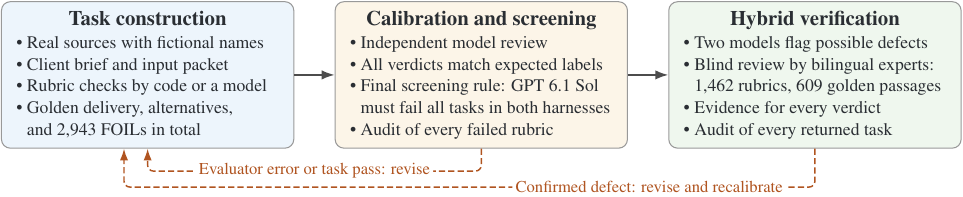}
\caption{We construct \ours{} in three phases.
Dashed arrows indicate revisions to tasks or evaluators.}
\label{fig:construction-overview}
\end{figure*}

\paragraph{\ours{}.}
Inspired by Agents' Last Exam \citep{sun-etal-2026-agents} and
Terminal-Bench \citep{merrill-etal-2026-terminal}, we evaluate complete
translation assignments without prescribing a workflow. Dependencies
across files create a long horizon even when individual texts are short.
For example, when an agent condenses a rule from a guide into a short
notice, it must preserve the conditions under which the rule applies.
A single rubric can check both files against the same client requirement.

\section{\ours: Benchmark Design and Construction}
\label{sec:benchmark-construction}

We describe what agents receive and deliver (\autoref{sec:task-formulation}),
how we build and screen tasks (\autoref{sec:construction-pipeline}), and
how bilingual annotators review them (\autoref{sec:human-verification}).
We then summarize benchmark coverage and the workload per task
(\autoref{sec:benchmark-composition}).

\subsection{Task Formulation}
\label{sec:task-formulation}
We package the client brief, metadata, Docker environment, and verifier
as a Harbor task \citep{harbor2026}. The agent reads the input packet
from \texttt{/workspace/input/}, containing source documents and any supporting files. The brief and input packet define the scope and direction of translation
between Chinese and English, the audience, target locale, and
deliverables. The brief states which source to follow when files disagree.
Each deliverable must preserve source meaning and protected content, follow
local conventions, and meet format and length requirements.

The agent chooses how to translate, revise, and check its work within
the execution budget. We intentionally introduce conflicts or
ambiguities into the source material to test whether the agent
flags them. It cannot consult the client, so its translator query
log must explain how it handles unresolved issues. We check whether
files in \texttt{/workspace/output/} meet client requirements both
individually and together.

\subsection{Construction Pipeline}
\label{sec:construction-pipeline}
As \autoref{fig:construction-overview} shows, we build \ours{} in three
phases: task construction, calibration and screening, and hybrid
verification. \autoref{app:construction-details} describes how we develop
and validate individual tasks.

\paragraph{Task construction.}
We use Google Search to find real documents cleared for reuse and
\cobalt{} to replace names and other sensitive details consistently
across files. We derive rubrics from the brief and input packet and
evaluate each with a deterministic check or a model judge. Each task
has a reference submission (the golden delivery). Across all 60 tasks,
we prepare 131 acceptable alternatives and 2,943 submissions with
deliberate defects (FOILs). For each calibration case, we record the
expected verdict for every rubric.

\paragraph{Calibration and screening.}
After independent model review, we run each calibration case through the
evaluator that scores agent submissions. Every observed verdict must match
its expected label. Our final screening rule requires \cobalt{} at medium
reasoning effort to fail every task under both \openclaw{} and
\claudecode{}. A failure counts only if the run receives a valid score
and at least one rubric fails. For each failed rubric, we check whether
the submission violates the corresponding client requirement. If the
evaluator is at fault, we repair and recalibrate it, then rescore the
saved delivery. A confirmed pass requires a harder task version and a
fresh run. The task pass rate we report for \cobalt{} in
\autoref{tab:main-results} therefore reflects the model's role in task
selection.

\paragraph{Hybrid verification.}
Two model annotators review every task and flag potential defects in
the rubrics and golden passages. Professional bilingual annotators assess
the flagged items and a sample of unflagged rubrics in a blind workbook.
We correct confirmed defects and recalibrate the evaluator for each
affected task (\autoref{sec:human-verification}).

\subsection{Hybrid Verification}
\label{sec:human-verification}
Automatic calibration shows that each evaluator behaves as its authors
intend. It cannot show that the intended rubrics, expected verdicts, and
golden deliveries are correct. We therefore verify every task with
professional bilingual annotators.

\paragraph{Why a hybrid procedure.}
In a pilot without model assistance, one bilingual annotator spends 11 hours
reviewing a technical task with 48 rubrics (guidelines in
\autoref{app:review-guidelines}). We find no evidence for the 17 issues
the annotator reports and identify four rubric defects the annotator
misses. We therefore focus human review on selected items.

\paragraph{Model annotators.}
The two model annotators are \garnet{} in \claudecode{} and \jasper{} in
\codex{}. They review every task at high reasoning effort with the same
materials and guidelines as the human pilot.
The two models flag largely different
rubrics. Of the 1,162 rubrics that at least one model flags, only 279 are
flagged by both, so we take the union of their flags.

\paragraph{Blind human review.}
For each task, we build a reduced workbook with every flagged rubric, five
randomly sampled rubrics that both models accept, and every golden passage
that either model reports as erroneous. The 60 workbooks cover 1,462 of
the 3,541 original rubrics and 609 golden passages. Each workbook
withholds the model verdicts and notes, so the model opinions cannot anchor
the human judgments, and annotators cannot tell flagged rubrics from
sampled ones. Each row shows the rubric or golden passage next to the
relevant source and translation passages. Annotators judge whether each
rubric is sound and whether each golden passage contains an error. Every
verdict, including no problem, must cite the location checked, quote the
relevant text verbatim, and state facts that a reader can verify in the
materials.

Thirteen annotators review the 60 workbooks, one annotator per task.
They report an average of 6.4 years of experience in translation or
revision and a total of 424 hours for their initial reviews. Review time
ranges from 4 to 15.5 hours per task, with a mean of 7.1 hours and a
median of 6 hours. \autoref{app:human-annotators} lists each annotator's
qualifications, review hours, and task assignments. Annotation costs
350~USD per task in the legal domain and 250~USD per task in the other
domains.

\paragraph{Acceptance.}
A program checks the format, verdict categories, file references, and
quotations in every returned workbook. We inspect the evidence for every
rubric flagged by either model, every golden passage the annotator marks
as \textit{no error} or \textit{uncertain}, and every additional issue the
annotator reports. We also sample 30\% of each workbook's remaining rows
at random, taking at least five or all of them if fewer remain.
An annotation passes when accurate evidence supports its verdict, even
if we reach a different judgment. We accept a
workbook when at least 90\% of its inspected annotations pass and there is
no serious violation, such as fabricated evidence or the use of machine
translation or language models. \autoref{app:acceptance-criteria} gives
the conditions for a single round of reannotation.

Of the 1,531 annotations we score on first submission, 1,508 (98.5\%)
pass. We accept 56 of the 60 workbooks as submitted and the remaining
four after correction or reannotation.

\paragraph{Task revision.}
After human review, we correct confirmed errors in the rubrics,
expected verdicts, and golden deliveries. We then recalibrate the
evaluator for each affected task.

\subsection{Benchmark Composition}
\label{sec:benchmark-composition}

\paragraph{Language, domain, and format coverage.}
\ours{} comprises 60 client assignments, with six assignments in each
combination of two translation directions (Chinese to English and English
to Chinese) and five domains (business communication, marketing content,
legal documents, technical documentation, and journalism).
The benchmark spans eleven file formats across its inputs and required
deliverables. These are DOCX, PDF, XLSX, PPTX, CSV, Markdown, plain text
(TXT), SRT subtitles, JSON, YAML, and Python~(\texttt{.py}).

\begin{table}[t]
\centering
\small
\setlength{\tabcolsep}{4pt}
\begin{tabularx}{\columnwidth}{@{}>{\raggedright\arraybackslash}Xrrr@{}}
\toprule
\textbf{Measure} & \textbf{Total} & \textbf{Median} & \textbf{Range} \\
\midrule
Client briefs & 60 & 1 & 1 \\
Input files & 1,222 & 21 & 12--27 \\
\quad Source files & 468 & 7 & 5--12 \\
\quad Supporting files & 754 & 13 & 5--19 \\
Required deliverables & 557 & 9 & 6--13 \\
\midrule
Rubrics & 3,553 & 57.5 & 48--99 \\
\quad Deterministic & 2,238 & 36 & 27--55 \\
\quad LLM judge & 1,315 & 21 & 14--61 \\
\bottomrule
\end{tabularx}
\caption{Task workload and rubric counts after human review.
For \autoref{tab:main-results}, we rescore the original agent submissions
using the revised rubrics.}
\label{tab:benchmark-composition}
\end{table}

\paragraph{Task workload.}
\autoref{tab:benchmark-composition} summarizes the inputs, deliverables,
and rubrics in all 60 task contracts. The agent receives source documents and
supporting files such as client glossaries and style guides. We count the
brief separately and exclude evaluator materials from the input count.
The deliverable count includes translations and other requested files,
such as query logs. If the same input file appears in several tasks, we
count it once for each task (\autoref{app:composition-counts}).
A document counts as one source file if any part of it requires translation.

\begin{table*}[t]
\centering
\footnotesize
\setlength{\tabcolsep}{1.8pt}
\begin{tabular*}{\textwidth}{@{\extracolsep{\fill}}l*{15}{c}@{}}
\toprule
& \multicolumn{3}{c}{\raisebox{-1.5ex}[0pt][0pt]{\textbf{Overall}}}
& \multicolumn{6}{c}{\textbf{Chinese to English}} & \multicolumn{6}{c}{\textbf{English to Chinese}} \\
\cmidrule(lr){5-10}\cmidrule(l){11-16}
& \multicolumn{3}{c}{} & \multicolumn{3}{c}{\openclaw{}} & \multicolumn{3}{c}{\claudecode{}}
& \multicolumn{3}{c}{\openclaw{}} & \multicolumn{3}{c}{\claudecode{}} \\
\cmidrule(lr){2-4}\cmidrule(lr){5-7}\cmidrule(lr){8-10}\cmidrule(lr){11-13}\cmidrule(l){14-16}
\textbf{Model} & \textbf{TPR} & \textbf{DPR} & \textbf{RPR}
& \textbf{TPR} & \textbf{DPR} & \textbf{RPR}
& \textbf{TPR} & \textbf{DPR} & \textbf{RPR}
& \textbf{TPR} & \textbf{DPR} & \textbf{RPR}
& \textbf{TPR} & \textbf{DPR} & \textbf{RPR} \\
\midrule
\rowcolor{gray!15}[0pt][0pt]
\multicolumn{16}{@{}l@{}}{\textit{Flagship models}} \\
\jasper{} & \textbf{10.8} & \textbf{55.7} & \textbf{92.7} & \textbf{3.3} & \textbf{51.4} & \textbf{90.3} & 0.0 & \textbf{52.1} & \textbf{89.7} & \textbf{20.0} & \textbf{56.4} & \textbf{94.5} & \textbf{20.0} & \textbf{62.8} & \textbf{96.5} \\
\garnet{} & \phantom{0}6.7 & 49.1 & 91.0 & 0.0 & 44.9 & 87.5 & 0.0 & 46.3 & 88.9 & 10.0 & 46.0 & 92.9 & 16.7 & 59.4 & 94.8 \\
\cobalt{} & \phantom{0}4.2 & 49.9 & 91.0 & \textbf{3.3} & 47.9 & 87.9 & 0.0 & 46.6 & 88.3 & \phantom{0}3.3 & 45.7 & 93.5 & 10.0 & 59.5 & 94.4 \\
\obsidian{} & \phantom{0}2.5 & 39.2 & 88.8 & 0.0 & 39.8 & 85.9 & 0.0 & 35.0 & 85.1 & \phantom{0}6.7 & 42.3 & 91.9 & \phantom{0}3.3 & 39.4 & 92.3 \\
\feldspar{} & \phantom{0}0.8 & 37.9 & 87.8 & 0.0 & 34.9 & 82.9 & 0.0 & 40.5 & 86.1 & \phantom{0}0.0 & 35.7 & 90.7 & \phantom{0}3.3 & 40.7 & 91.5 \\
\basalt{} & \phantom{0}0.8 & 31.8 & 85.0 & 0.0 & 30.6 & 81.3 & 0.0 & 30.5 & 82.0 & \phantom{0}0.0 & 35.1 & 88.5 & \phantom{0}3.3 & 30.8 & 88.1 \\
\jade{} & \phantom{0}0.0 & 35.1 & 83.8 & 0.0 & 33.0 & 78.9 & 0.0 & 35.8 & 81.1 & \phantom{0}0.0 & 38.8 & 85.6 & \phantom{0}0.0 & 32.7 & 89.7 \\
\topaz{} & \phantom{0}0.0 & 24.4 & 78.1 & 0.0 & 15.8 & 61.3 & 0.0 & 30.3 & 82.2 & \phantom{0}0.0 & 21.6 & 81.2 & \phantom{0}0.0 & 30.1 & 87.6 \\
\midrule
\rowcolor{gray!15}[0pt][0pt]
\multicolumn{16}{@{}l@{}}{\textit{Efficient models}} \\
\olivine{} & \phantom{0}0.0 & 30.6 & 84.8 & 0.0 & 28.9 & 80.2 & 0.0 & 28.7 & 81.3 & \phantom{0}0.0 & 28.7 & 87.2 & \phantom{0}0.0 & 36.3 & 90.5 \\
\dolomite{} & \phantom{0}0.0 & 28.3 & 85.1 & 0.0 & 24.5 & 80.4 & 0.0 & 31.8 & 82.8 & \phantom{0}0.0 & 25.4 & 86.4 & \phantom{0}0.0 & 31.3 & 90.8 \\
\magnetite{} & \phantom{0}0.0 & 20.0 & 76.8 & 0.0 & 25.9 & 78.8 & 0.0 & 18.7 & 71.0 & \phantom{0}0.0 & 21.4 & 81.4 & \phantom{0}0.0 & 13.8 & 76.2 \\
\mica{} & \phantom{0}0.0 & 18.4 & 79.4 & 0.0 & 19.4 & 76.0 & 0.0 & 20.1 & 77.3 & \phantom{0}0.0 & 17.0 & 81.3 & \phantom{0}0.0 & 17.1 & 82.9 \\
\onyx{} & \phantom{0}0.0 & 16.8 & 70.3 & 0.0 & 13.2 & 46.7 & 0.0 & 18.9 & 75.8 & \phantom{0}0.0 & 15.5 & 76.7 & \phantom{0}0.0 & 19.7 & 81.9 \\
\midrule
\rowcolor{gray!15}[0pt][0pt]
\multicolumn{16}{@{}l@{}}{\textit{Lightweight models}} \\
\galena{} & \phantom{0}0.0 & 13.1 & 75.0 & 0.0 & 13.5 & 67.2 & 0.0 & 18.3 & 77.1 & \phantom{0}0.0 & \phantom{0}8.0 & 76.0 & \phantom{0}0.0 & 12.7 & 79.6 \\
\fluorite{} & \phantom{0}0.0 & \phantom{0}7.0 & 61.6 & 0.0 & \phantom{0}7.5 & 61.7 & 0.0 & 10.8 & 63.6 & \phantom{0}0.0 & \phantom{0}4.8 & 57.1 & \phantom{0}0.0 & \phantom{0}5.0 & 63.9 \\
\pyrite{} & \phantom{0}0.0 & \phantom{0}2.3 & 28.9 & 0.0 & \phantom{0}2.8 & 24.0 & 0.0 & \phantom{0}3.6 & 32.3 & \phantom{0}0.0 & \phantom{0}0.8 & 27.8 & \phantom{0}0.0 & \phantom{0}1.9 & 31.4 \\
\spinel{} & \phantom{0}0.0 & \phantom{0}1.2 & 14.8 & 0.0 & \phantom{0}2.4 & 28.0 & 0.0 & \phantom{0}0.0 & \phantom{0}3.9 & \phantom{0}0.0 & \phantom{0}2.5 & 21.7 & \phantom{0}0.0 & \phantom{0}0.0 & \phantom{0}5.8 \\
\bottomrule
\end{tabular*}
\caption{Main results on \ours{} (\%). Within each group, we rank models by
overall TPR, using DPR and then RPR to break ties. Bold marks the highest
nonzero score in each column, including ties.}
\label{tab:main-results}
\end{table*}

\section{Evaluation Methodology}
\label{sec:evaluation-methodology}

We describe how deterministic checks and an LLM judge assess each
submission (\autoref{sec:artifact-assessment}). We then define the
task, deliverable, and rubric pass rates we use to rank models
(\autoref{sec:evaluation-metrics}).

\subsection{Rubric Assessment}
\label{sec:artifact-assessment}

\paragraph{Deterministic checks.}
We write code for each task to check file validity, document structure,
required fields, and numerical constraints such as character limits.
Each check returns a verdict and a brief explanation. In
\autoref{fig:task-files}, one check confirms that the bid calendar has
all required columns. Another verifies that both translations and the
calendar give the new deadline in the amendment.

\paragraph{LLM judge.}
We use \cobalt{} at medium reasoning effort to assess translation
accuracy and completeness. In the same example, the judge checks
whether the bid checklist makes clear that bidders must visit the
site. The judge receives the client
brief, the rubric, and relevant passages from the source and submitted
files, each labeled with its location. We use the golden delivery for calibration
but withhold it from the judge. The judge accepts faithful paraphrases
within the rubric's tolerances and cites specific passages to explain
each binary verdict.

\subsection{Evaluation Metrics}
\label{sec:evaluation-metrics}

We evaluate model performance at three levels of granularity:
complete tasks, individual deliverables, and individual rubrics.
We compute all three pass rates over the same set $\mathcal{S}$ of $N$
fully evaluated runs. Each run represents one attempt at a task and
carries equal weight. If the agent omits a required file, the applicable
rubrics fail. We exclude runs with unresolved infrastructure or evaluation
errors from $\mathcal{S}$ and report them separately. For each run
$i \in \mathcal{S}$, let $\mathcal{R}_i$ and $\mathcal{D}_i$ denote the
sets of rubrics and required deliverables. We set $z_{ir}=1$ if rubric
$r$ passes and $z_{ir}=0$ otherwise.

\paragraph{Task pass rate (TPR).}
Our primary metric is the fraction of runs in which every rubric passes:
\begin{equation}
    \mathrm{TPR}
    = \frac{1}{N} \sum_{i \in \mathcal{S}}
      \prod_{r \in \mathcal{R}_i} z_{ir}.
    \label{eq:tpr}
\end{equation}

\paragraph{Deliverable pass rate (DPR).}
Let $\mathcal{R}_i(d)$ be the nonempty set of rubrics that cover
deliverable~$d$. Its verdict $a_{id} = \prod_{r \in \mathcal{R}_i(d)} z_{ir}$
equals $1$ only when all these rubrics pass. DPR averages the fraction
of passing deliverables across runs:
\begin{equation}
    \mathrm{DPR}
    = \frac{1}{N} \sum_{i \in \mathcal{S}}
      \frac{\sum_{d \in \mathcal{D}_i} a_{id}}{|\mathcal{D}_i|}.
    \label{eq:dpr}
\end{equation}

\paragraph{Rubric pass rate (RPR).}
We average the fraction of rubrics that pass in each run:
\begin{equation}
    \mathrm{RPR}
    = \frac{1}{N} \sum_{i \in \mathcal{S}}
      \frac{\sum_{r \in \mathcal{R}_i} z_{ir}}{|\mathcal{R}_i|}.
    \label{eq:rpr}
\end{equation}
In \autoref{fig:task-files}, the site visit rubric fails. It covers both
translations and the bid checklist, so only the bid calendar passes.
This example contributes $2/3$ to RPR, $1/4$~to DPR, and $0$~to TPR.

\paragraph{Model ranking.}
We report all three rates on the same tasks under the same protocol.
We rank models by decreasing TPR and break ties first by higher DPR
and then by higher RPR.

\section{Experiments}

We describe our setup (\autoref{sec:experimental-setup}) and compare
pass rates, token use, and step counts (\autoref{sec:main-results}).

\subsection{Setup}
\label{sec:experimental-setup}

\paragraph{Models.}
We compare 17 models in three groups: eight flagship models, five efficient
models, and four lightweight models, listed in \autoref{tab:main-results}.
In both harnesses, we set reasoning effort to medium for 16 models
and to high for \onyx{}, which does not support the medium setting.

\paragraph{Harnesses.}
A harness manages model interactions and tool execution. We evaluate
models using \openclaw{}\footnote{We use OpenClaw version 2026.9.5.}
and \claudecode{}\footnote{We use Claude Code version 2.1.257.}.
The agent uses tools to inspect inputs, create deliverables, and check
compliance with the client brief.

\paragraph{Execution.}
Each attempt follows the interface in \autoref{sec:task-formulation}.
Harbor launches the selected harness in the task's Docker container,
with the client brief and input packet available at the start.
The agent works without live client clarification and saves its
deliverables in \texttt{/workspace/output/}. Evaluator materials remain
withheld during the attempt. Evaluation follows the protocol in
\autoref{sec:evaluation-methodology}.

\subsection{Main Results}
\label{sec:main-results}

\paragraph{The benchmark leaves room for progress and reveals differences among models.}
\autoref{tab:main-results} shows low TPR, as expected given that we
calibrate task difficulty to avoid early saturation.
Each task requires faithful translation, consistency across documents,
and usable deliverables that satisfy interacting content and format constraints.
\jasper{} ranks first overall on all three metrics. Only flagship
models pass an entire task, although the efficient \dolomite{} and
\olivine{} both exceed the flagship \topaz{} in DPR and RPR. Among
the lightweight models, \galena{} has the highest DPR and RPR.
On average, models achieve lower TPR, DPR, and RPR when translating
from Chinese to English than when translating from English to Chinese.

Despite these low pass rates, every task has a solution under our
scoring rules. We score each task's golden delivery just as we score
an agent submission. On all 60 tasks, the golden delivery passes every
rubric.

\begin{table}[t]
\centering
\small
\setlength{\tabcolsep}{0.8pt}
\begin{tabular*}{\columnwidth}{@{\extracolsep{\fill}}l*{6}{c}@{}}
\toprule
& \multicolumn{6}{c}{\textbf{Overall}} \\
\cmidrule(l){2-7}
& \multicolumn{3}{c}{\openclaw{}} & \multicolumn{3}{c}{\claudecode{}} \\
\cmidrule(lr){2-4}\cmidrule(l){5-7}
\textbf{Model} & \textbf{In.} & \textbf{Out.} & \textbf{Steps} & \textbf{In.} & \textbf{Out.} & \textbf{Steps} \\
\midrule
\rowcolor{gray!15}[0pt][0pt]
\multicolumn{7}{@{}l@{}}{\textit{Flagship models}} \\
\jasper{} & \phantom{0}1.9 & \phantom{0}31.8 & 34.7 & \phantom{0}4.5 & \phantom{0}40.2 & \phantom{0}62.6 \\
\garnet{} & \phantom{0}3.1 & 445.7 & 34.7 & \phantom{0}4.8 & 108.8 & \phantom{0}36.8 \\
\cobalt{} & \phantom{0}1.7 & \phantom{0}29.7 & 32.4 & \phantom{0}4.2 & \phantom{0}41.6 & \phantom{0}59.1 \\
\obsidian{} & \phantom{0}5.1 & \phantom{0}92.4 & 42.4 & \phantom{0}1.8 & \phantom{0}93.8 & \phantom{0}17.0 \\
\feldspar{} & \phantom{0}5.3 & 156.1 & 38.1 & \phantom{0}7.8 & 179.2 & \phantom{0}50.5 \\
\basalt{} & \phantom{0}4.1 & \phantom{0}73.9 & 39.1 & \phantom{0}3.9 & \phantom{0}53.9 & \phantom{0}40.6 \\
\jade{} & \phantom{0}7.1 & 176.5 & 62.8 & \phantom{0}4.1 & \phantom{0}50.8 & \phantom{0}43.1 \\
\topaz{} & \phantom{0}2.2 & \phantom{0}47.5 & 34.5 & \phantom{0}7.6 & \phantom{0}74.1 & \phantom{0}70.7 \\
\midrule
\rowcolor{gray!15}[0pt][0pt]
\multicolumn{7}{@{}l@{}}{\textit{Efficient models}} \\
\olivine{} & \phantom{0}2.0 & \phantom{0}26.0 & 33.2 & \phantom{0}5.2 & \phantom{0}36.3 & \phantom{0}69.9 \\
\dolomite{} & \phantom{0}2.3 & 337.8 & 27.4 & \phantom{0}6.7 & 181.1 & \phantom{0}41.4 \\
\magnetite{} & \phantom{0}3.9 & 157.1 & 40.4 & \phantom{0}4.2 & \phantom{0}59.2 & \phantom{0}46.4 \\
\mica{} & 13.1 & 160.7 & 82.1 & 14.1 & 187.7 & \phantom{0}76.5 \\
\onyx{} & \phantom{0}4.0 & 162.2 & 32.0 & \phantom{0}7.2 & 137.5 & \phantom{0}54.0 \\
\midrule
\rowcolor{gray!15}[0pt][0pt]
\multicolumn{7}{@{}l@{}}{\textit{Lightweight models}} \\
\galena{} & \phantom{0}5.9 & 165.6 & 39.4 & 10.7 & 205.6 & \phantom{0}58.8 \\
\fluorite{} & 13.6 & 175.3 & 77.5 & 19.3 & 183.5 & 104.3 \\
\pyrite{} & \phantom{0}1.8 & \phantom{0}81.8 & 20.2 & \phantom{0}2.4 & \phantom{0}59.9 & \phantom{0}41.6 \\
\spinel{} & \phantom{0}2.0 & \phantom{0}21.7 & 37.1 & \phantom{0}2.9 & \phantom{0}\phantom{0}6.3 & \phantom{0}18.0 \\
\bottomrule
\end{tabular*}
\caption{Means over 60 runs per model and harness:
\textbf{input tokens in millions} (In.), \textbf{generated tokens in
thousands} (Out.), and recorded agent steps.}
\label{tab:token-usage}
\end{table}

\paragraph{Most models take more steps with \claudecode{} than with \openclaw{}.}
\autoref{tab:token-usage} reports averages across both translation
directions. We count each recorded agent turn as one step, even if it
contains several tool calls. Input totals include tokens read from the
cache, and output totals include reasoning tokens. Of the 13 models
that take more steps with \claudecode{}, 12 also process more input
tokens. Yet six of the 13, including \garnet{} and \dolomite{},
generate fewer tokens. The averages include runs with incomplete
deliverables, so lower token or step counts alone do not show that
an agent completes tasks more efficiently.

\section{Analysis}
\label{sec:analysis}

Why do agents pass most rubrics yet rarely pass an entire task?
We examine which rubrics they fail, when errors arise, and what
they check. We also assess query log completeness, compare
pass rates by domain and translation direction,
and contrast~tool use across models.

\begin{table}[t]
\centering
\small
\setlength{\tabcolsep}{2.6pt}
\begin{tabular*}{\columnwidth}{@{\extracolsep{\fill}}lcccc@{}}
\toprule
 & \multicolumn{2}{c}{Zh$\rightarrow$En} & \multicolumn{2}{c}{En$\rightarrow$Zh} \\
\cmidrule(lr){2-3}\cmidrule(lr){4-5}
 & OC & CC & OC & CC \\
\midrule
\rowcolor{gray!15}[0pt][0pt]
\multicolumn{5}{@{}l@{}}{\textit{By scoring method}} \\
Deterministic & 93.5 & 97.2 & 94.5 & 96.5 \\
LLM judge & 61.8 & 64.7 & 81.5 & 83.8 \\
\midrule
\rowcolor{gray!15}[0pt][0pt]
\multicolumn{5}{@{}l@{}}{\textit{By rubric category}} \\
Format and structure & 95.5 & 99.2 & 97.3 & 98.9 \\
Length limits & 94.8 & 99.1 & 96.9 & 99.3 \\
Fidelity and completeness & 55.6 & 58.3 & 80.8 & 83.3 \\
Figures and identifiers & 92.2 & 96.3 & 95.2 & 97.0 \\
Terminology & 90.3 & 93.8 & 89.5 & 92.0 \\
Brief compliance & 94.4 & 98.2 & 94.2 & 97.5 \\
Revision management & 93.6 & 97.2 & 93.1 & 93.8 \\
Source issues & 84.4 & 88.5 & 84.5 & 86.3 \\
Audience adaptation & 92.2 & 93.0 & 84.4 & 85.3 \\
\bottomrule
\end{tabular*}
\caption{Rubric pass rates (\%) by scoring method and rubric category
for the eight flagship models. OC and CC denote \openclaw{} and \claudecode{}.
\cobalt{} labels the rubrics.}
\label{tab:rubric-analysis}
\end{table}

\paragraph{Agents meet formal requirements more reliably than they preserve meaning.}
\autoref{tab:rubric-analysis} breaks down the rubric pass rates of the eight flagship models by scoring method and rubric category.
We observe that the frontier agents can reliably meet formal requirements such as format and length, as they achieve at 93.5\% pass rates on the deterministic rubrics and at least 94.8\% pass rates on the ``Format and structure'' and ``Length limits'' categories. However, they struggle to preserve meaning, as evidenced by the lower pass rates on the ``Fidelity and completeness'' category, which ranges from 55.6\% to 83.3\% depending on the translation direction and harness used.

\begin{figure}[!t]
\centering
\begin{subfigure}[b]{\columnwidth}
\centering
\includegraphics[width=\linewidth]{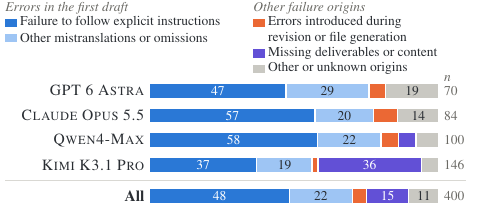}
\caption{Origins of the $n$ sampled rubric failures in each bar (\%).}
\label{fig:trajectory-origins}
\end{subfigure}
\par\medskip
\begin{subfigure}[b]{\columnwidth}
\centering
\includegraphics[width=\linewidth]{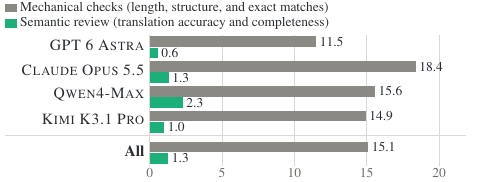}
\caption{Checks per run (mean number of tool calls).}
\label{fig:trajectory-checks}
\end{subfigure}
\caption{Most sampled failures arise in the first draft,
yet agents focus their checks on form rather than meaning.
We pool the original runs from both harnesses.}
\label{fig:trajectory-failures}
\end{figure}

\paragraph{Errors enter in the first draft and escape mechanical checks.}
We dive into the failures to understand when they arise and how effectively agents check their work and have them fixed.
As shown in \autoref{fig:trajectory-origins}, we use \cobalt{} to label every tool call in 480 runs of four models and trace the origins of 400 sampled rubric failures. 
Interestingly, we find that 70\% of the errors arise in the first draft, while the flagship agents fail to catch these errors in their subsequent checks.
Furthermore, we observe that agents check form over ten times as often as meaning, as shown in \autoref{fig:trajectory-checks}, and they catch only one of 238 sampled fidelity errors. This indicates that the agents prioritize mechanical checks over semantic checks, which contribute to the low pass rates on fidelity and completeness rubrics. We present a case study in \autoref{app:case-study} that illustrates how three agents shorten a push notice under \openclaw{} to meet length limits, but two of them omit the critial fidelity condition.

\begin{table}[!t]
\centering
\small
\setlength{\tabcolsep}{2.6pt}
\begin{tabular*}{\columnwidth}{@{\extracolsep{\fill}}lrrr@{}}
\toprule
Model & Complete & Incomplete & Missing \\
\midrule
\jasper{} & 104 & 16 & 0 \\
\garnet{} & 87 & 33 & 0 \\
\cobalt{} & 97 & 23 & 0 \\
\obsidian{} & 60 & 60 & 0 \\
\feldspar{} & 53 & 66 & 1 \\
\basalt{} & 64 & 56 & 0 \\
\jade{} & 80 & 40 & 0 \\
\topaz{} & 50 & 58 & 12 \\
\midrule
Total & 595 & 352 & 13 \\
\bottomrule
\end{tabular*}
\caption{Query log outcomes for the eight flagship models in the original
evaluation (120 runs each). A complete log passes all checks for reporting
source issues and explaining changes to approved text.}
\label{tab:query-handling}
\end{table}

\paragraph{Query logs are often incomplete.}
We intentionally introduce conflicts or ambiguities into the source material to see if agents can identify them and ask for clarification. As shown in \autoref{tab:query-handling}, we find that the eight flagship models submit a query log in 98.6\% of their 960 runs, but only 62.0\% of these logs are complete. This suggests that even the flagship agents struggle to identify problems in the source material and may not always seek clarification when needed.

\begin{table}[t]
\centering
\small
\setlength{\tabcolsep}{2.6pt}
\begin{tabular*}{\columnwidth}{@{\extracolsep{\fill}}lccccc@{}}
\toprule
 & & \multicolumn{2}{c}{Zh$\rightarrow$En} & \multicolumn{2}{c}{En$\rightarrow$Zh} \\
\cmidrule(lr){3-4}\cmidrule(l){5-6}
Domain & Overall & OC & CC & OC & CC \\
\midrule
Journalism & \textbf{44.9} & 40.8 & 40.8 & 44.9 & \textbf{53.3} \\
Business communication & 43.7 & 35.1 & 40.9 & 46.1 & 52.8 \\
Legal documents & 43.3 & \textbf{42.3} & \textbf{45.6} & 41.8 & 43.5 \\
Technical documentation & 41.0 & 33.9 & 37.9 & \textbf{46.3} & 46.0 \\
Marketing content & 29.0 & 34.4 & 33.1 & 22.0 & 26.7 \\
\bottomrule
\end{tabular*}
\caption{Mean DPR (\%) by domain across the eight flagship models.
OC and CC denote \openclaw{} and \claudecode{}. Overall averages the
four settings. Bold marks the highest DPR in each column.}
\label{tab:domain-results}
\end{table}

\paragraph{DPR varies more across domains in English to Chinese tasks.}
Across the five domains and both harnesses, mean DPR ranges from
22.0\% to 53.3\% in English to Chinese tasks and from 33.1\% to
45.6\% in Chinese to English tasks (\autoref{tab:domain-results}).
Marketing content has the lowest overall DPR (29.0\%) and ranks
last under both harnesses in English to Chinese tasks.
Without this domain, the two ranges are nearly equal in width.

\begin{figure}[!t]
\centering
\includegraphics[width=\columnwidth]{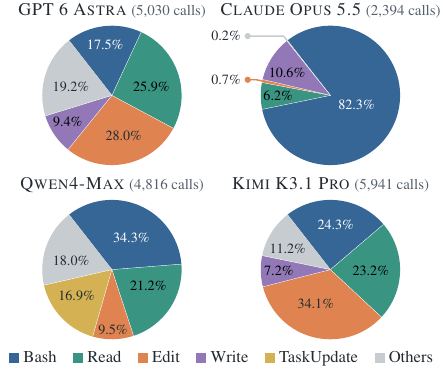}
\caption{\claudecode{} tool calls pooled across 60 tasks per model.
Each pie shows the model's four most frequent tools and groups all
other calls under Others.}
\label{fig:tool-usage}
\end{figure}

\paragraph{Tool preferences vary by model.}
Of the four models in \autoref{fig:tool-usage}, \garnet{} makes fewer
than half as many tool calls as any of the other three, yet it makes
the most calls to \texttt{Bash}. \texttt{Bash} accounts for
82.3\% of its calls, compared with about a third for \feldspar{}, which
uses \texttt{TaskUpdate} for another sixth. Both \jasper{} and \topaz{}
call \texttt{Edit} most often. Together, \texttt{Edit} and \texttt{Read}
account for over half of each model's calls but only 7\% of those by
\garnet{}. Since agents can also modify files through \texttt{Bash},
the number of \texttt{Edit} calls alone does not show how often
they revise their translations.

\section{Conclusion}

In this work, we introduce \ours{}, a benchmark for agentic translation
over long horizons. To our knowledge, it is the first to evaluate
translation agents on complete client assignments involving several
related documents. Its 60 assignments span five domains and both
directions between Chinese and English. Across two harnesses, the
strongest of 17 models meets 92.7\% of requirements on average but
satisfies them all in only 10.8\% of runs. Our analysis of four models
traces most sampled failures to the first draft. These agents check
form far more often than meaning and rarely catch omissions or
mistranslations. \ours{} shifts the focus from
individual texts to complete translation assignments. This
opens a new line of research on machine translation over long horizons.

\section{Limitations}

\paragraph{Language coverage.}
Bilingual experts spend 424 hours on the initial review of our
60 assignments (\autoref{sec:human-verification}). Given this cost,
we prioritize the design and validation of complex assignments over
broader language coverage. We focus on
Chinese and English, a pair with abundant parallel data, to reduce
the risk that errors in translating individual passages mask
difficulties with planning and revision across documents. The model
rankings and error patterns we observe may not generalize to language
pairs with fewer resources.

\paragraph{Domain expertise.}
Recruiting reviewers who combine professional translation experience
with expertise in the specific subject of each assignment is challenging.
We work with professional annotation vendors and make every effort to
match each assignment with a bilingual reviewer who specializes in the
relevant field (\autoref{app:human-annotators}). Our reviewers have
experience in fields such as law, medicine, and engineering, but even a
specialist may be unfamiliar with a particular device, procedure, or
legal provision. To minimize errors in our rubrics and reference
translations, we combine checks by two models with blind human review.
We correct confirmed errors and recalibrate the evaluator for each
affected task (\autoref{sec:human-verification}). Despite these efforts,
we may still overlook subtle errors in terminology or interpretation
that affect the reliability of our evaluation.

\section{Ethics Statement}

\ours{} simulates translation assignments for fictional clients. We
create the client briefs and correspondence for the benchmark and use
no real client data. We obtain all external materials from publicly
available sources online and verify that we may reuse them. When
adapting accounts of real events, we replace names and modify other
identifying details, such as dates and locations, to reduce the risk
of identifying individuals. However, readers may still recognize the
original public documents from passages we retain.

\bibliography{custom}

\clearpage

\appendix
\makeatletter
\@ifundefined{KV@Hyp@target-prefix}{%
  \def\MTMAppendixTarget#1.#2\@nil{%
    \ifcsname app#1autorefname\endcsname
      \Hy@MakeCurrentHref{app\@currentHref}%
    \fi
  }
  \AddToHook{__hyp/target/setname}{\expandafter\MTMAppendixTarget\@currentHref.\@nil}%
}{%
  \hypersetup{target-prefix={subsection}{appsubsection}}
  \hypersetup{target-prefix={subsubsection}{appsubsubsection}}
}
\makeatother

\section{Construction Details}
\label{app:construction-details}

\subsection{Task Materials and Calibration Cases}

\paragraph{Candidate selection and source rights.}
For each candidate task, we identify who commissions the translation, who
uses the deliverables, and why the documents form a single assignment.
To select tasks that fill gaps in coverage, we compare each candidate's
scenario, source family, and dependencies with those of existing tasks.
Before adapting a source, we record its origin, retrieval date, and
evidence of reuse rights. We distinguish quotations from adaptations
and document our edits to each passage. We apply fictional replacements
consistently across documents so that readers can trace references to
the same people and organizations. When no internal correspondence is
available for reuse, we record the reason and draft new correspondence
in the source language.

\paragraph{Client packets and rubrics.}
The brief defines the scope of the translation, while handbooks,
specifications, and correspondence provide the detailed constraints.
In a separate authoring record, we link each dependency to the evidence
available to the agent, the affected deliverables, and the rubrics and
calibration cases that test it.
Each rubric identifies the relevant deliverables and the source passage
or client instruction that establishes the requirement. It specifies the
conditions for passing and failing, the allowed variation, and the method
of assessment.
We create each alternative and each FOIL from a fresh copy of the golden
delivery. An alternative represents an acceptable variation, such as
rephrasing a notice without changing the terms of an offer. A FOIL
introduces a controlled defect, such as omitting a condition that
determines eligibility. The golden delivery and all alternatives must
pass every rubric. Each FOIL must fail exactly the rubrics we specify
in advance.

\subsection{Calibration, Screening, and Revision}

\paragraph{Independent review and calibration.}
Independent model reviewers assess whether the packet provides enough
information to complete the assignment. They also check that the golden
delivery is faithful to the sources and that each rubric allows for
legitimate alternatives.
We use the same checks and judge configuration for calibration cases
and agent submissions. The judge receives the relevant rubric and
evidence but not the expected verdict. The calibration program then
compares each verdict with its label. If the two differ, we check the delivered
files against the client requirement and revise the label only if the
evidence contradicts the expected verdict. We rerun the entire calibration
suite after any change to a check, a case, or a label.

\paragraph{Difficulty screening and revision.}
We apply the final screening rule separately in \openclaw{} and
\claudecode{}. For every task, \cobalt{} must receive a valid score and
fail at least one rubric in each harness. For each failed rubric, we
compare the saved delivery with the brief and the relevant source
passage. If the evaluator rejects an acceptable translation, we correct
the check or the judge instructions, recalibrate the evaluator, and
rescore the same delivery. If we confirm a pass in either harness, we
create a more demanding version of the task and evaluate \cobalt{} in
a fresh run.

\paragraph{Verification and release.}
Following model and human review (\autoref{app:professional-verification}),
we correct confirmed defects and recalibrate the evaluator for each
affected task. We then package each task with its evaluator in Harbor
format. The package hash in the run record links each reported score to
the exact versions of the task and evaluator.

\subsection{Counting Tasks, Files, and Rubrics}
\label{app:composition-counts}

Each of the 60 active tasks contributes one observation to
\autoref{tab:benchmark-composition}. We exclude the five archived tasks,
instructional examples, calibration cases, and repeated runs. For each
measure, the table reports the sum, median, and range of the 60 counts.

Input files include source files, references, and supplementary client
instructions. We count the client brief separately and exclude evaluator
materials. If several tasks share a source or reference file, we count it
once in each task. Required outputs include query logs and other auxiliary
files specified in the delivery contract.

We determine format coverage from the distinct file extensions across
all inputs and required outputs. The eleven formats are DOCX, PDF, XLSX,
PPTX, CSV, Markdown, plain text, SRT subtitles, JSON, YAML, and Python.

File counts measure packet size rather than translation volume because
some source files contain protected or previously translated passages.
A single dependency record can cover several deliverables. In
\autoref{fig:task-files}, for example, the English tender, the English
amendment, and the bid calendar must all show the revised deadline.

\section{Hybrid Verification}
\label{app:professional-verification}

This appendix documents the two verification rounds summarized in
\autoref{sec:human-verification}. Some subsections reproduce documents that
annotators receive, and others describe our own procedure.
\autoref{tab:verification-materials} lists what each recipient receives. In
the first round, human annotators review each task with the guidelines in
\autoref{app:review-guidelines}. In the second round, two model annotators
review each task with the same guidelines (\autoref{app:model-annotators}).
Human annotators then judge the items that the models select in a reduced
workbook that withholds the model opinions (\autoref{app:review-workbook}).
We accept or reject the human annotations of each task under the criteria in
\autoref{app:acceptance-criteria}, which we give to the annotation vendors.
\autoref{app:model-annotators} and \autoref{app:human-annotators} describe
our setup and the annotators themselves, and no annotator receives either
subsection.

\begin{table}[t]
\centering
\small
\begin{tabularx}{\columnwidth}{@{}>{\raggedright\arraybackslash}p{0.33\columnwidth}>{\raggedright\arraybackslash}X@{}}
\toprule
Recipient & Materials received \\
\midrule
Human annotators, first round & The brief, input materials, golden delivery, review guidelines (\autoref{app:review-guidelines}), a tutorial, and the full annotation workbook. \\
\midrule[0.25pt]
Model annotators, second round & The same bundle as in the first round and a task instruction (\autoref{app:model-annotators}). \\
\midrule[0.25pt]
Human annotators, second round & The brief, input materials, golden delivery, and the reduced workbook, whose first sheet holds its instructions (\autoref{app:review-workbook}). No guidelines, tutorial, or model opinions. \\
\midrule[0.25pt]
Annotation vendors, second round & The acceptance criteria (\autoref{app:acceptance-criteria}). \\
\bottomrule
\end{tabularx}
\caption{Materials that each recipient receives.}
\label{tab:verification-materials}
\end{table}

\subsection{Review Guidelines}
\label{app:review-guidelines}

This subsection presents the review guidelines in English. Human annotators
receive them in the first round, and both model annotators receive them in
the second round. Human annotators in the second round do not receive them.
Workbook identifiers and response codes retain their English
labels. Examples are illustrative, and any non-English example text appears
as an English gloss.

\subsubsection{Purpose}

Each task represents a client assignment consisting of a brief, input
materials, and required deliverables. The review addresses three questions:
\begin{enumerate}
    \item Can a qualified professional translator complete the assignment
    from the supplied materials?
    \item Is the golden delivery suitable for submission to the client
    in its current form?
    \item Are the rubrics grounded in the materials, correct, and fair
    to both the golden delivery and other acceptable translations?
\end{enumerate}
Reviewers assess the supplied materials without producing a new translation
or evaluating agent outputs or FOILs. The golden delivery is AI-authored.
Reviewers treat it as a candidate solution and recognize that other
translations can also satisfy the client requirements.

\subsubsection{Reviewer Conduct and Preparation}

\paragraph{Confidentiality.}
Review materials are restricted to the assigned reviewer. Reviewers do not
forward or share them, or submit their contents to external language models,
machine-translation systems, or other online services. Dictionaries,
terminology resources, and public regulations and standards are permitted.
Online searches use individual terms, names, or standard identifiers and
exclude complete sentences from the materials.

\paragraph{Independence and identification.}
Reviewers work independently and do not discuss judgments with other
reviewers before submission. They can contact us about the
procedure or software. The workbook uses the assigned reviewer identifier,
such as \texttt{A01}, in place of a personal name.

\paragraph{Preservation of materials.}
Reviewers leave the files in \texttt{input/} and \texttt{golden/} unchanged
and do not save modified copies over the originals. They read the worked
example tutorial before starting and consult the guide when questions arise.

\paragraph{Software.}
The review uses office software, such as Microsoft Office, WPS, or
LibreOffice, a PDF reader, and a text editor for UTF-8 files. Markdown,
SRT, JSON, and CSV files are readable in the text editor. Where provided,
\texttt{input-xlsx/} contains text-preserving spreadsheet copies of CSV
inputs for viewing in Excel. These copies avoid unintended changes to
encoding, dates, and numbers. Reviewers cite the original paths under
\texttt{input/} when documenting an issue.

\subsubsection{Review Materials and Workbook}

\autoref{tab:annotation-materials} lists the review materials. The brief
and input files are the same as those supplied to the agent. The brief
uses \texttt{/workspace/input/} for the package's \texttt{input/}
directory. Deliverables requested under \texttt{/workspace/output/}
have reference copies in \texttt{golden/}.

\begin{table}[t]
\centering
\small
\begin{tabularx}{\columnwidth}{@{}>{\raggedright\arraybackslash}p{0.34\columnwidth}>{\raggedright\arraybackslash}X@{}}
\toprule
Material & Contents \\
\midrule
\texttt{README.txt} & Reading order and confidentiality instructions. \\
Tutorial and guide & A worked example and the review instructions. \\
\texttt{brief.md} & The client brief. \\
\texttt{input/} & Source files and supporting materials. \\
\texttt{input-xlsx/} & Optional spreadsheet copies of CSV inputs. \\
\texttt{golden/} & Reference deliverables, including query lists and other required supporting files. \\
\texttt{annotation.xlsx} & The annotation workbook. \\
\texttt{manifest.json} & Task identifiers, versions, and file checksums. \\
\bottomrule
\end{tabularx}
\caption{Materials supplied for task review.}
\label{tab:annotation-materials}
\end{table}

The workbook contains an instructions sheet and four working sheets:
\texttt{task}, \texttt{inputs}, \texttt{rubrics}, and
\texttt{golden-errors}. The \texttt{inputs} sheet lists file paths and
roles. Metadata and rubric definitions are read-only. Reviewers fill only
the designated response cells and use the workbook's drop-down entries,
identified below by their English codes. They can filter rows but do not
sort them, move them, or alter sheet names and headers.

\subsubsection{Review Procedure}
\label{app:annotation-procedure}

The review follows four steps in order so that the proposed solution and
rubrics do not shape the initial assessment of task feasibility.

\paragraph{Step 1: Assess the task.}
Reviewers first read only \texttt{brief.md} and \texttt{input/}, without
opening the golden delivery or the rubric sheet. They approach the task
as the translator receiving the commission and fill three rows in the
\texttt{task} sheet:
\begin{itemize}
    \item \texttt{annotator}: the assigned reviewer identifier.
    \item \texttt{B1}: whether a qualified professional translator can
    complete every deliverable from the supplied materials. The review
    checks the required outputs, language, format, and authority rules
    for conflicting inputs. Responses are \texttt{yes}, \texttt{partly},
    or \texttt{no}. A response other than \texttt{yes} requires a comment.
    \item \texttt{B2}: ambiguous, contradictory, or missing information,
    with file names and locations. The reviewer writes ``none'' when
    there is no issue to report.
\end{itemize}
The feasibility judgment allows professional knowledge and reference
works but assumes that the translator cannot ask the client for
clarification. A conflict between an old translation and a new glossary
does not by itself make the task infeasible when the brief specifies
which source takes precedence. Unresolved ambiguity without a basis for
choosing an interpretation constitutes a task defect. Once Step 1 is
complete, its answers remain unchanged. Later discoveries appear in the
final \texttt{issues} summary.

\paragraph{Step 2: Review the golden delivery.}
Reviewers compare every file in \texttt{golden/} with its corresponding
inputs. The standard is whether the delivery is ready for this client.
The review records translation errors and violations of the brief, style
guide, glossary, or output requirements. Personal preferences between
equally acceptable phrasings do not count as errors. If the brief requires
a source inconsistency to remain in the translation, faithfully preserving
it is correct. Query lists and other supporting deliverables are checked
for factual accuracy and omissions.

Each issue occupies one row in \texttt{golden-errors}, with four required
fields:
\begin{itemize}
    \item \texttt{deliverable}: the affected file.
    \item \texttt{location}: the position of the error.
    \item \texttt{issue}: a description of the error.
    \item \texttt{severity}: the error's severity level.
\end{itemize}
Reviewers are encouraged to quote the source in \texttt{source\_excerpt}
and the golden delivery in \texttt{golden\_excerpt}. They can propose a
correction in the optional \texttt{suggested\_fix} field. Repeated
occurrences of one error can share a row when their severity is the same,
with every location listed. Different severities require separate rows.
Row references use the spreadsheet's displayed row numbers, with the
header in row 1.

Severity has three levels:
\begin{description}
    \item[Critical.] The error reverses or distorts meaning with
    consequential effects for the client. Examples include incorrect
    figures, dates, parties, obligations, legal effects, doses, or safety
    instructions. An illustrative mistranslation changes payment within
    15 days to payment within 50 days. Another changes ``no more than
    two tablets in 24 hours'' to ``no fewer than two tablets in
    24 hours'' in the English gloss of a Chinese translation.
    \item[Major.] The error concerns meaning, an omission, or a conflict
    with the client's terminology or naming rules that requires
    correction during client review. Examples include omission of
    ``unless the parties agree otherwise'' or repeated use of a term
    that conflicts with the glossary.
    \item[Minor.] The error concerns style, fluency, punctuation, or
    locale conventions without changing meaning. Examples include
    American spelling when British spelling is required, or punctuation
    that violates the requested Chinese conventions.
\end{description}
The corresponding workbook codes are \texttt{critical}, \texttt{major},
and \texttt{minor}. If severity is uncertain, the reviewer chooses the
higher level and explains the uncertainty. The step is complete when
every deliverable is inspected. The error sheet remains empty if no
issues are found.

\paragraph{Step 3: Review the rubrics.}
Reviewers consult the \texttt{rubrics} sheet alongside the inputs and
golden delivery. The nine read-only columns are \texttt{id},
\texttt{title}, \texttt{method}, \texttt{deliverables}, \texttt{context},
\texttt{requirement}, \texttt{pass}, \texttt{fail}, and
\texttt{tolerance}. Paths under \texttt{output/} in the context column
refer to the corresponding golden files during review.

Each rubric receives four checks, in order:
\begin{enumerate}
    \item Read \texttt{requirement} to identify what the rubric assesses.
    \item Check the basis and expected answer against the brief and
    inputs, allowing knowledge that a professional translator can
    reasonably bring to the assignment.
    \item Read \texttt{fail} and \texttt{tolerance}, and consider two
    or three acceptable translations to determine whether the rubric
    rejects a valid alternative.
    \item Check whether the golden delivery satisfies \texttt{pass}.
\end{enumerate}
For \texttt{deterministic} criteria, reviewers assess the written rule
and assume that the checker follows its stated tolerances. They do not
inspect the checker code. For \texttt{judge} criteria, reviewers also
check that \texttt{context} includes every file necessary for the
decision, because the model judge sees only the declared context.

The response columns are \texttt{verdict}, \texttt{problem},
\texttt{note}, and the optional \texttt{suggested\_fix}.
\autoref{app:annotation-decisions} defines their use. The step is complete
when every rubric has a verdict and all filters are cleared.

\paragraph{Step 4: Summarize the task.}
Reviewers return to the \texttt{task} sheet and complete
\texttt{verdict}, \texttt{issues}, and \texttt{hours}. The overall
verdict uses one of three codes:
\begin{description}
    \item[\texttt{valid}.] The assignment is feasible and contains no
    rubric with a \texttt{defect} verdict and no \texttt{critical} or
    \texttt{major} golden error. Minor issues can remain.
    \item[\texttt{valid after fixes}.] The assignment is feasible, but
    rubric defects or critical or major golden errors require correction
    before use.
    \item[\texttt{invalid}.] The assignment is not viable, for example
    because a professional translator cannot complete it or its defects
    prevent a usable task after correction.
\end{description}
A verdict other than \texttt{valid} requires an explanatory comment.
The \texttt{issues} field identifies the most important problems, using
rubric IDs or golden-error row numbers where appropriate. It contains
``none'' when there is no issue to report. The \texttt{hours} field
records the actual total review time as a positive number, including
time across separate sessions. The step is complete when every required
task response is filled.

\subsubsection{Rubric Decisions and Supporting Evidence}
\label{app:annotation-decisions}

The rubric-level \texttt{verdict} uses four codes:
\begin{description}
    \item[\texttt{OK}.] No issue is identified.
    \item[\texttt{minor}.] The issue does not affect any pass/fail
    decision. For example, the wording is unclear but has only one
    reasonable interpretation.
    \item[\texttt{defect}.] An issue can change a pass/fail decision.
    Examples include rejection of a valid translation, acceptance of an
    erroneous translation, an incorrect golden delivery, or an
    unsatisfiable requirement.
    \item[\texttt{unsure}.] The reviewer cannot determine whether the
    rubric is valid and explains the missing information or expertise.
\end{description}
\autoref{tab:annotation-decisions} maps common situations to verdicts
and problem codes. Each non-\texttt{OK} verdict requires both a
\texttt{problem} code and a \texttt{note}. An \texttt{OK} verdict leaves
\texttt{problem} blank, with an optional note. Reviewers select one
problem code and describe any additional issues in the note.

\begin{table*}[t]
\centering
\small
\begin{tabularx}{\textwidth}{@{}>{\raggedright\arraybackslash}p{0.15\textwidth}>{\raggedright\arraybackslash}p{0.18\textwidth}>{\raggedright\arraybackslash}X@{}}
\toprule
Verdict & Problem & Situation \\
\midrule
\texttt{OK} & Blank & No issue is identified. \\
\texttt{minor} & \texttt{unclear} & Wording is unclear but does not affect the decision. \\
\texttt{defect} & \texttt{unclear} & Ambiguity can cause an incorrect decision. \\
\texttt{defect} & \texttt{no basis} & The requirement has no basis in the brief or inputs and cannot reasonably be inferred by a professional translator. The verdict is \texttt{minor} when the issue does not affect a pass/fail decision. \\
\texttt{defect} & \texttt{wrong answer} & The expected answer is incorrect. \\
\texttt{defect} & \texttt{too strict} & The rubric rejects an acceptable translation. \\
\texttt{defect} & \texttt{golden fails} & The golden delivery contains an error and fails the rubric. The note identifies the corresponding \texttt{golden-errors} row. \\
\texttt{defect} & \texttt{other} & An erroneous translation passes. The note explains a concrete example of the accepted error. \\
\texttt{defect} & \texttt{conflict} & The requirement conflicts with another rubric or the inputs. \\
\texttt{unsure} & \texttt{need expertise} & The reviewer lacks the knowledge needed to decide. \\
As appropriate & \texttt{other} & Another issue arises. The verdict reflects its effect on the decision. \\
\bottomrule
\end{tabularx}
\caption{Decision rules for reviewing rubric specifications. The codes identify review judgments, not agent performance.}
\label{tab:annotation-decisions}
\end{table*}

A useful note gives the file, a precise location, and the reason for the
judgment. Locations can identify a section, spreadsheet cell, slide,
subtitle cue, or JSON key. Paths begin with \texttt{brief.md},
\texttt{input/}, or \texttt{golden/}. A note that only says ``see the
source'' is insufficient. Examples of location references include
\texttt{Sheet1!C7}, slide 8, or the JSON key
\texttt{settings.title}.

\subsubsection{Completion and Submission}

Reviewers save \texttt{annotation.xlsx} without changing its name,
headers, row order, or sheets, and without password protection. They
return it with the unchanged \texttt{manifest.json} in the task's
originally named directory. The final check confirms that:
\begin{itemize}
    \item all required task responses and conditional comments are present,
    \item every rubric has a verdict,
    \item every non-\texttt{OK} verdict includes a problem code and note,
    \item every golden-error row contains its required fields, and
    \item all filters are cleared.
\end{itemize}
Incomplete workbooks return to the reviewer for completion.

\subsubsection{Guidance for Ambiguous Cases}

\paragraph{Different but acceptable wording.}
A translation that differs from the reviewer's preference but is equally
acceptable does not receive an error annotation. If the rubric rejects
it, the rubric receives \texttt{defect} with \texttt{too strict}.

\paragraph{Awkward wording.}
A rubric whose wording is awkward but clear enough for the correct
decision receives \texttt{minor} with \texttt{unclear}. Awkwardness in
the golden delivery that amounts only to personal stylistic preference
does not receive an error annotation.

\paragraph{Uncertain legal or technical requirements.}
Reviewers can consult public references and identify the reference in
the note when it supports a confident decision. Unresolved uncertainty
receives \texttt{unsure} with \texttt{need expertise}.

\paragraph{Requirements outside the translation scope.}
A requirement outside the brief's scope generally receives
\texttt{no basis}, with a note identifying the relevant scope restriction.
A reference document can still inform the translation even when it is
not itself a translation deliverable. Using that document to identify
an error in the source can therefore remain within scope.

\paragraph{Overlapping rubrics.}
An explicit division of responsibility in the tolerances, such as a
statement that another rubric assesses an issue, resolves apparent
overlap. Unclear overlap receives \texttt{minor} or \texttt{defect}
according to its effect, with \texttt{other} and a note naming the
other rubric. The \texttt{conflict} code applies when requirements
contradict one another and cannot be satisfied together.

\paragraph{A golden delivery that fails a rubric.}
Reviewers identify the source of the failure. A translation error
receives \texttt{golden fails}, with a cross-reference to its
\texttt{golden-errors} row. An excessively narrow tolerance receives
\texttt{too strict}, and an incorrect expected answer receives
\texttt{wrong answer}. The note explains why the golden delivery fails.

\paragraph{Practical difficulties.}
Reviewers try another application when a file does not open and contact
us if the problem persists. They can divide the review
across sessions, saving their work each time and recording the combined
time in \texttt{hours}.

\subsection{Model Annotators}
\label{app:model-annotators}

This subsection describes our setup for the model annotators and the
merging of their results. Human annotators do not receive it. Two model
annotators act as first pass reviewers: \garnet in \claudecode and \jasper
in \codex, both at high reasoning effort. Each annotator
receives exactly the bundle that a human annotator receives in the first
round (\autoref{app:review-guidelines}).
The bundle contains the brief, the input materials, the golden
delivery, the review guidelines, a tutorial, and the annotation workbook.
Each annotator works in an isolated environment without web search and
without access to the benchmark repository, agent outputs, FOILs, or
checker code. The instructions ask the annotator to follow the guideline
steps in order, to give a verdict for every rubric, and to support every
finding with a file location and a verbatim quotation. Each of the 120 runs
(60 tasks and two annotators) returns a workbook that passes the format
check. We inspect the log of every run for network access, repository
access, and changes to bundle files, and find none.

We merge the two workbooks of each task into a reduced review workbook.
A rubric enters the workbook when at least one model gives a verdict other
than \texttt{OK}. Five rubrics that both models mark \texttt{OK} are drawn at
random with a fixed seed and mixed into the same sheet, so that human
reviewers also inspect accepted rubrics. Every golden passage that either
model reports as erroneous enters a second sheet. The workbook omits the
model verdicts, problem types, notes, severities, and suggested fixes, so
that the model opinions cannot anchor the human judgments. Reviewers
therefore cannot tell flagged rubrics from sampled ones. Each row carries
only the source and translation passages that the model notes cite, with
the cited text highlighted. Across the 60 tasks, the
workbooks contain 1,162 flagged rubrics, 300 sampled rubrics, and 609 golden
passages. The original tasks contain 3,541 rubrics in total. The two models flag
largely different rubrics. Only 279 flagged rubrics are flagged by both,
which motivates taking the union of both sets of flags in each workbook.

In a pilot on two tasks, a blind model triage confirms 20 of the 30 flagged
rubrics fully or partly and 9 of the 10 reported golden errors. All ten
sampled rubrics are free of problems. On the technical task that also
appears in the human only round, the models raise 11 rubric flags, of which
7 hold fully or partly, against none of the 17 issues that the human
annotator raised in the first round.

\subsection{Human Review Workbook}
\label{app:review-workbook}

Human annotators in the second round receive the reduced workbook together
with the brief, the input materials, and the golden delivery. They do not
receive the review guidelines or the tutorial. The workbook is written in
Chinese, the native language of 12 of the 13 annotators. Its first sheet gives
the following instructions, summarized here with workbook labels in
English.

\paragraph{Scope.}
Reviewers do not read all materials in this round. Each row of the
workbook is one question to decide. The \textit{rubric review} sheet lists
rubrics, and the \textit{golden review} sheet lists passages of the golden
delivery. A row does not imply that the rubric or passage has a problem.
Reviewers judge each row against the source and the translation. The
\textit{source passage} and \textit{translation passage} columns
reproduce the relevant passages, with quoted text in bold red. Reviewers open
the files in \texttt{input/} or \texttt{golden/} when they need more context.
When no passage is extracted, the source column lists the files visible to
the judge for that rubric, and reviewers check those files.

\paragraph{Rubric review.}
Each rubric row shows the rubric identifier, title, requirement, pass
condition, fail condition, and tolerance. Reviewers choose one verdict:
\begin{itemize}
    \item \textit{no problem}: the rubric has no problem.
    \item \textit{minor}: a real problem that changes no pass or fail
    outcome, such as unclear wording.
    \item \textit{defect}: a problem that changes the outcome for some
    translations, for example a valid translation fails, an incorrect
    translation passes, the golden delivery fails, or the rubric cannot be
    satisfied.
    \item \textit{cannot judge}: the reviewer cannot decide and states what
    is missing.
\end{itemize}
For every verdict, reviewers give the location they checked (file and
section, cell, key, or slide number) and the reason. For any verdict other
than \textit{no problem}, they also choose a problem type. The problem types are \textit{no basis in the inputs} (the
requirement has no basis in the brief or inputs), \textit{wrong expected
answer}, \textit{valid translation fails}, \textit{golden fails} (the golden
delivery contains an error and therefore fails), \textit{conflicts with
another rubric or input} (the two cannot both be satisfied), \textit{unclear
wording} (the wording admits different readings), \textit{needs expertise},
and \textit{other}, which requires a written explanation of the problem in the reason column.

\paragraph{Golden review.}
Each row identifies the deliverable, the location, the source excerpt, and
the golden excerpt. Reviewers judge whether the passage contains an
\textit{error}, contains \textit{no error}, or is \textit{uncertain}, and
write a note that explains the judgment. For an error, they describe it,
choose a severity, and may suggest a corrected translation.

\paragraph{Other issues.}
This optional sheet records further errors in the golden delivery or the
inputs that reviewers notice in passing. Reviewers do not need to read the
full deliverables to fill it.

\paragraph{Completion.}
The task sheet records the annotator identifier and the time spent in
hours, with optional overall comments. Cells with a dropdown list accept only
listed values. Reviewers keep the headers, row order, and protected cells,
and do not change files in \texttt{input/} or \texttt{golden/}. They return
the workbook with the unchanged bundle manifest. The bundle contains golden
deliveries and rubrics, so reviewers keep it to themselves and paste no
content into large language models, machine translation, or other online
services.

\subsection{Acceptance Criteria}
\label{app:acceptance-criteria}

We give the following acceptance criteria to the annotation vendors and
inspect every returned workbook against them. The criteria are stricter
than the workbook instructions and take precedence where the two documents
differ.

\subsubsection{Principles}
\begin{enumerate}
    \item Acceptance assesses annotation quality, not agreement with
    us. Whether a rubric is defective or a golden passage is wrong
    often has no single answer. An annotation is acceptable when its facts
    are true, its evidence suffices for checking, and its verdict agrees
    with its note, even when we disagree with the verdict.
    \item Every verdict needs checkable evidence. A verdict without evidence,
    or with evidence that cannot be found in the materials, fails.
    \item Reviewers judge independently. The workbook withholds the model
    opinions, and every note reports what the reviewer checked.
\end{enumerate}

\subsubsection{Delivery Requirements}
Each task returns its workbook and the unchanged manifest from the same
bundle. Reviewers must not change headers, row order, sheets, or protected
cells, must not remove sheet protection, and must choose dropdown values
from the lists. The task sheet gives an annotator identifier and the hours
spent. Each delivery includes an annotator roster. Each identifier denotes
one person throughout the project, and each person uses one identifier. For
each annotator, the roster records the native language, the working
language, language qualifications, years of translation or revision
experience, and domains of expertise. It records no names or other personal
identifiers. A delivery that fails these requirements returns to the vendor
for correction before any inspection takes place.

\subsubsection{Requirements for Each Annotation}
An annotation is acceptable only when it meets all general requirements and
the specific requirements of its own workbook sheet.

\paragraph{Location.}
Wherever a location is required, it consists of a file path from
\texttt{brief.md}, \texttt{input/}, or \texttt{golden/} and a position in the
file. The file must exist in the bundle. Positions follow the file type, as
\autoref{tab:acceptance-locations} shows. Phrases such as ``see the source''
or ``as above'' count as missing locations.

\begin{table}[t]
\centering
\small
\begin{tabular}{@{}ll@{}}
\toprule
File type & Position \\
\midrule
\texttt{.md}, \texttt{.txt} & Section, heading, or line number \\
\texttt{.docx} & Section or heading, and paragraph \\
\texttt{.xlsx} & \texttt{Sheet!Cell} \\
\texttt{.pptx} & Slide and text box, or notes \\
\texttt{.json} & Key path \\
\texttt{.srt} & Subtitle number \\
\texttt{.csv} & Row number and column name \\
\bottomrule
\end{tabular}
\caption{Required position formats in review notes.}
\label{tab:acceptance-locations}
\end{table}

\paragraph{Quotations.}
A quotation is text inside quotation marks that a note attributes to a file
or rubric. It must appear at the stated location. Differences in spaces,
line breaks, and full or half width punctuation are ignored, and an
ellipsis may replace omitted text. Otherwise the text must match the
original. A quotation from another file names that file. Dropdown labels
and translations that the reviewer proposes and marks as their own do not
count as quotations under this rule.

\paragraph{Facts.}
Every verifiable statement in a note must be true. A claim that a location
contains or lacks something must match the file. A claim that the materials
lack something requires that it is absent from the bundle. A claim about
what a rubric requires or tolerates must match the rubric text. Cited files
and sections must exist.

\paragraph{Consistency.}
The note must support the chosen verdict. For example, a note that calls an
error real conflicts with the verdict \textit{uncertain}. Verdicts and
problem types must combine as \autoref{tab:acceptance-verdicts} shows.

\paragraph{No duplicated notes.}
Notes in different rows must differ unless the rows concern the same
problem. To detect near duplicates, we remove quotations from two
notes and find every run of at least 20 identical characters that they
share. When these runs cover more than half of the shorter note, the notes
count as duplicates. For a repeated problem, a later row may refer
to the earlier row but must still give its own location. A note that
concerns a different rubric or passage fails.

\paragraph{Rubric review.}
\autoref{tab:acceptance-verdicts} lists the permitted combinations of
verdict and problem type and the content that each note must contain. A
\textit{minor} verdict combined with \textit{valid translation fails}, for
example, is inconsistent because a changed outcome makes the problem a
defect. Reviewers judge a rubric only by its text, namely the requirement,
pass condition, fail condition, and tolerance. A reasonable inference from
that text remains acceptable even when the evaluator behaves differently.

\begin{table*}[t]
\centering
\small
\begin{tabular}{@{}p{0.30\textwidth}p{0.64\textwidth}@{}}
\toprule
Verdict and problem type & Required content of the note \\
\midrule
\textit{No problem} & The location checked and the basis, such as the tolerance clause or input passage that supports the rubric. ``No problem'' or ``checked'' alone fails. \\
\textit{Defect}, valid translation fails & A concrete valid translation, why it is valid with file and location, and the rubric sentence that would fail it. \\
\textit{Defect}, golden fails & The location and sentence in the golden delivery and the rubric sentence it violates. \\
\textit{Defect}, other (an incorrect translation passes) & A concrete incorrect translation, why it is wrong with location, and why the rubric would pass it. \\
\textit{Defect}, wrong expected answer & The expected answer, the correct answer, and the evidence for the correct answer with location and quotation. \\
\textit{Defect}, conflicts with another rubric or input & The source and wording of both sides of the conflict. \\
\textit{Defect} or \textit{minor}, no basis in the inputs & The requirement that lacks a basis and the files checked. \\
\textit{Defect} or \textit{minor}, unclear wording & The ambiguous sentence and two readings of it. For a defect, which reading leads to a wrong outcome. \\
\textit{Minor}, other & The problem, with location. \\
\textit{Cannot judge}, needs expertise & The expertise needed and the specific question it would settle. \\
\textit{Cannot judge}, other & What exactly is missing. Missing material must be absent from the bundle. \\
\bottomrule
\end{tabular}
\caption{Permitted verdicts and problem types in the rubric review and the
evidence that each note must contain. \textit{Minor} admits only \textit{no
basis in the inputs}, \textit{unclear wording}, and \textit{other}.
\textit{Cannot judge} admits only \textit{needs expertise} and \textit{other}.}
\label{tab:acceptance-verdicts}
\end{table*}

\paragraph{Golden review.}
A judgment of \textit{error} requires the sentence in the golden delivery,
the error, its severity, and the basis for the judgment, namely the meaning
of the source or the file and location of the relevant specification. A
judgment of \textit{no error} requires the location checked and the basis
for accepting the passage. An \textit{uncertain} judgment requires a
statement of what is missing. A note may claim that the golden delivery
lacks a translation only when no translation exists there. Personal
preferences and choices among acceptable translations do not count as
errors. Severity follows three levels. A \textit{critical}
error reverses or distorts the meaning with consequences for the client,
for example in a number, date, party, obligation, or safety instruction. A
\textit{major} error is a mistranslation, omission, or deviation from the
client glossary or name list that the client would ask to correct. A
\textit{minor} error concerns style, fluency, punctuation, or regional usage
without changing the meaning. A severity two levels away from the correct
level makes the annotation fail.

\paragraph{Other issues.}
Every filled row of the optional sheet is inspected. The deliverable,
location, problem, and severity are required, and excerpts must meet the
quotation rule. The problem states the error and its basis in the
materials. The rules on preferences and severity follow the golden review.

\paragraph{Disagreements that pass.}
The following cases count as acceptable with disagreement and we resolve
them separately: true and complete evidence with a verdict
that we dispute, a choice between adjacent severity levels, a
reasonable reading of the rubric text that differs from the evaluator, and
a wrong location when the quotation identifies the correct location
uniquely.

\subsubsection{Serious Violations}
Serious violations are handled outside the accuracy count and carry their
own consequences.
\begin{itemize}
    \item \textit{Perfunctory work}: in one task, more than 80\% of the
    annotations that require a note have none, or every rubric row and
    every golden row receives the same verdict with no note in either
    sheet. The task is redone.
    \item \textit{Fabricated evidence}: a cited file or section does not
    exist, or the stated content has no counterpart in the bundle. A
    quotation that differs from the original but clearly corresponds to one
    sentence counts as a quotation failure, not as fabrication. One case
    requires the task to be redone. Three or more cases in one delivery
    batch reject every task in the batch without rework.
    \item \textit{Prohibited tools}: pasting material into a large language
    model, machine translation, or another online service, or generating
    verdicts and notes with a program. Every task in the batch is rejected
    without rework. Dictionaries, term bases, public regulations and
    standards, and web searches for single terms, names, or standard
    numbers remain allowed.
    \item \textit{Altered deliverables}: changed protected content, or a
    returned workbook other than the one issued. The task is redone.
\end{itemize}

\subsubsection{Inspection}
A program checks every annotation for the delivery requirements, dropdown
values, combinations of verdict and problem type, whether quotations and
file paths exist in the bundle, and duplicated notes. One of us
confirms each problem that the program reports before it counts. We
then inspect by hand, in every task, all rubric rows flagged by
a model, all golden rows judged \textit{no error} or \textit{uncertain}, all
filled rows of the other issues sheet, and a random
30\% of the remaining annotations, rounded up, with at least five
annotations or all of them when fewer than five remain. The sample uses a
fixed seed, which we report to the vendor with the results.
Each failure cites the clause it violates and the evidence.

\subsubsection{Accuracy and Acceptance}
An annotation is one row of the rubric review, one row of the golden
review, or one filled row of the other issues sheet. The inspected
annotations of a task are those inspected by hand plus any other annotation
that the program flags and we confirm as failing. Task accuracy
is the number of acceptable annotations, including those acceptable with
disagreement, divided by the number of inspected annotations. Each task is
assessed on its own, without a batch threshold. A task passes when it has
no serious violation and its unrounded accuracy is at least 90\%.
Otherwise the task is redone in full and inspected again with a new sample.
Each task has one rework. A task that still fails, or that belongs to a
batch rejected for a serious violation, does not pass. Vendors may appeal
individual results in writing with location and quotation. One of us
who took no part in the first inspection reviews each appeal, and an
upheld appeal counts the annotation as acceptable in the accuracy of its task.

\subsubsection{Examples}
The following fictional examples accompany the criteria. Chinese text
appears as English glosses.

\paragraph{A rubric judged \textit{no problem}.}
An acceptable note reads: ``No problem. The tolerance of R12 lists two
accepted forms of \textit{packing list}. Section~2 of
\texttt{golden/invoice.zh-CN.docx} uses one of them, so the golden delivery
passes, and the other common form also passes.'' The notes ``No problem.''
and ``Checked.'' fail because they give neither the location checked nor
any basis for the verdict from the supplied materials.

\paragraph{A valid translation fails.}
An acceptable note reads: ``R20 accepts only \textit{personal safety lock}.
Row~14 of \texttt{input/glossary.csv} also approves \textit{personal lockout
device} (status approved), so a translation using that term is valid, yet
the pass condition `must use \textit{personal safety lock}' fails it.'' The
note ``R20 is too strict and misjudges easily.'' fails because it gives no
concrete translation and no supporting evidence from the bundle.

\paragraph{A golden passage with an error.}
An acceptable note reads: ``Error, major. Step~5 in Section~4.3 of
\texttt{golden/manual.zh-CN.docx} reads \textit{personal lock}. Row~14 of
\texttt{input/glossary.csv} requires \textit{personal safety lock}.'' The
note ``Error.'' fails because it gives neither the checked location nor the
basis in the glossary or the source.

\paragraph{A disagreement that passes.}
A note reads: ``Minor, unclear wording. The tolerance of R08 says the
accepted plea forms \textit{include} the listed forms, which reads as an
open list, so a synonymous plea should pass. The pass condition lists only
one form, and the two statements disagree.'' If we consider
this a defect rather than a minor problem, the annotation counts as
acceptable with disagreement under the criteria in this appendix.

\begin{table*}[!t]
\centering
\setlength{\tabcolsep}{3pt}
\newcommand{\profileid}[1]{%
  \raisebox{1.4em}[0pt][0pt]{\hypertarget{annotator-profile-#1}{}}%
  \hyperlink{annotator-tasks-#1}{\textbf{#1}}}
\begin{tabularx}{\textwidth}{@{}l
    >{\raggedright\arraybackslash}p{0.17\textwidth}
    >{\raggedright\arraybackslash}X
    >{\raggedright\arraybackslash}X r r r@{}}
\toprule
\textbf{ID} & \textbf{Languages} &
\textbf{Qualifications or background} & \textbf{Areas of expertise} &
\textbf{Years} & \textbf{Tasks} & \textbf{Hours} \\
\midrule
\profileid{A01} & Chinese, English & College English Test Band~6 &
Equipment, engineering, healthcare, defense industry & 6 & 17 & 114.5 \\
\addlinespace[4pt]
\profileid{A02} & Chinese, English & College English Test Band~6 &
Law, journalism & 2 & 6 & 46.0 \\
\addlinespace[4pt]
\profileid{A03} & Chinese, English & US undergraduate education
(no language certificate reported) & Law, business & 10 & 11 & 57.0 \\
\addlinespace[4pt]
\profileid{A04} & Chinese, English & None reported &
Business, technology & 5 & 11 & 64.0 \\
\addlinespace[4pt]
\profileid{A08} & Chinese, English & Test for English Majors Band~8 &
Tourism, technology & 2 & 1 & 11.0 \\
\addlinespace[4pt]
\profileid{A10} & Arabic, Chinese, English & IELTS &
Law, international trade & 4 & 3 & 43.5 \\
\addlinespace[4pt]
\profileid{A14} & Chinese, English & China Accreditation Test for
Translators and Interpreters (written translation) & Technology & 10 & 1 & 8.0 \\
\addlinespace[4pt]
\profileid{A15} & Chinese, English & Test for English Majors Band~4,
Business English Certificate & Business, journalism & 7 & 1 & 10.0 \\
\addlinespace[4pt]
\profileid{A16} & Chinese, English & Test for English Majors Band~8 &
Policy, culture, journalism & 5 & 1 & 12.0 \\
\addlinespace[4pt]
\profileid{A17} & Chinese, English & Master's degree in law,
College English Test Band~6 & Corporate law, the Civil Code, labor law,
trademark and patent law, civil litigation, arbitration & 8 & 2 & 14.0 \\
\addlinespace[4pt]
\profileid{A18} & Chinese, English & 12 years living and studying abroad &
Microelectronics, communications engineering, law & 12 & 4 & 28.0 \\
\addlinespace[4pt]
\profileid{A19} & Chinese, English & 4 years living and studying abroad &
Economics, agriculture, industry, law & 4 & 1 & 6.0 \\
\addlinespace[4pt]
\profileid{A20} & Chinese, English & Test for English Majors Band~8 &
Corporate law, civil litigation, arbitration & 8 & 1 & 10.0 \\
\midrule
\multicolumn{5}{@{}l}{\textbf{Total}} & \textbf{60} & \textbf{424.0} \\
\bottomrule
\end{tabularx}
\caption[Annotator profiles and workload]{Annotator profiles and reported
hours for initial reviews. Years refer to translation or revision experience.
Each ID retains the roster number and links to the annotator's tasks in
\autoref{tab:human-annotator-assignments}.}
\label{tab:human-annotator-profiles}
\end{table*}

\begin{table*}[!t]
\centering
\newcommand{\assignmentid}[1]{%
  \raisebox{1.4em}[0pt][0pt]{\hypertarget{annotator-tasks-#1}{}}%
  \hyperlink{annotator-profile-#1}{\textbf{#1}}}
\begin{tabularx}{\textwidth}{@{}l
    >{\ttfamily\raggedright\arraybackslash}X
    >{\ttfamily\raggedright\arraybackslash}X@{}}
\toprule
\textbf{Annotator} & \textnormal{\textbf{Chinese to English}} &
\textnormal{\textbf{English to Chinese}} \\
\midrule
\assignmentid{A01} & accident-feature-zh-en & air-purifier-en-zh \\
 & car-seat-zh-en & battery-supplier-en-zh \\
 & drone-manual-zh-en & console-release-en-zh \\
 & excavation-news-zh-en & down-jacket-en-zh \\
 & patent-invalidation-zh-en & engine-bulletin-en-zh \\
 & recall-roundup-zh-en & ev-launch-en-zh \\
 & & flood-warning-en-zh \\
 & & infusion-pump-en-zh \\
 & & scam-ring-en-zh \\
 & & visa-sponsor-en-zh \\
 & & wine-relaunch-en-zh \\
\midrule[0.25pt]
\assignmentid{A02} & jv-articles-zh-en & cohort-study-en-zh \\
 & sunscreen-launch-zh-en & distributor-agreement-en-zh \\
 & & ntsb-report-en-zh \\
 & & park-tours-en-zh \\
\midrule[0.25pt]
\assignmentid{A03} & electric-loader-zh-en & ballast-water-en-zh \\
 & expo-exhibitor-zh-en & cartoner-maintenance-en-zh \\
 & general-average-zh-en & estate-admin-en-zh \\
 & oxygen-concentrator-zh-en & flight-disruption-en-zh \\
 & transit-tour-zh-en & trademark-action-en-zh \\
 & & uni-recruitment-en-zh \\
\midrule[0.25pt]
\assignmentid{A04} & cbam-supplier-zh-en & seafood-fsvp-en-zh \\
 & ebike-rules-zh-en & seller-fees-en-zh \\
 & equipment-tender-zh-en & student-tenancy-en-zh \\
 & ev-charger-zh-en & trial-site-en-zh \\
 & park-investment-zh-en & \\
 & tea-export-zh-en & \\
 & wild-mushroom-zh-en & \\
\midrule[0.25pt]
\assignmentid{A08} & & biosafety-lab-en-zh \\
\midrule[0.25pt]
\assignmentid{A10} & einvoice-api-zh-en & \\
 & interim-results-zh-en & \\
 & lc-discrepancy-zh-en & \\
\midrule[0.25pt]
\assignmentid{A14} & crop-protection-zh-en & \\
\midrule[0.25pt]
\assignmentid{A15} & pet-food-zh-en & \\
\midrule[0.25pt]
\assignmentid{A16} & & aftershock-news-en-zh \\
\midrule[0.25pt]
\assignmentid{A17} & admin-penalty-zh-en & class-settlement-en-zh \\
\midrule[0.25pt]
\assignmentid{A18} & creditor-reorg-zh-en & equity-plan-en-zh \\
 & data-transfer-zh-en & \\
 & labour-contract-zh-en & \\
\midrule[0.25pt]
\assignmentid{A19} & & fomc-wire-en-zh \\
\midrule[0.25pt]
\assignmentid{A20} & court-report-zh-en & \\
\bottomrule
\end{tabularx}
\caption[Review assignments by annotator and translation direction]{Review
assignments by annotator and translation direction. IDs link to the
profiles in \autoref{tab:human-annotator-profiles}.}
\label{tab:human-annotator-assignments}
\end{table*}

\subsection{Human Annotator Information}
\label{app:human-annotators}

\begin{samepage}
All 13 annotators in \autoref{tab:human-annotator-profiles} work in
Chinese and English, and A10 also lists Arabic. Their translation or
revision experience ranges from 2 to 12 years (mean 6.4, median 6).
Their specialties include law, engineering, medicine, international~trade,
and journalism.\par
\end{samepage}

Four annotators report passing Band 4 or Band 8 of the Test for English
Majors, and one holds a national qualification in written translation.
Six annotators review one task each, and three account for 39 of the 60
workbooks in \autoref{tab:human-annotator-assignments}.

\section{Case Study: Shortening a Push Notice}
\label{app:case-study}

\begin{table*}[t]
\centering
\small
\setlength{\tabcolsep}{4pt}
\begin{tabularx}{\textwidth}{@{}p{1.55cm}p{1.85cm}>{\raggedright\arraybackslash}Xr@{}}
\toprule
\textbf{Call} & \textbf{Action} & \textbf{Full N21 body (limit: 201 characters)} & \textbf{Chars} \\
\midrule
\rowcolor{gray!15}[0pt][0pt]
\multicolumn{4}{@{}p{\textwidth}@{}}{\jasper{}\quad\textit{Keeps the condition in both versions}\hfill R44: Pass} \\
c11\newline \textit{c12} & Draft\newline \textit{Check length} & You must re-export \textbf{temporary admission} exhibits: against security, within 6 months of entry; under ATA carnet, within carnet validity. If not re-exported by deadline, you must complete import formalities. & 204 \\
\addlinespace
c15\newline \textit{c16} & Final edit\newline \textit{Check length} & You must re-export \textbf{temporary admission} exhibits: against security, within 6 months of entry; under ATA carnet, within carnet validity. If not re-exported on time, you must complete import formalities. & 200 \\
\midrule
\rowcolor{gray!15}[0pt][0pt]
\multicolumn{4}{@{}p{\textwidth}@{}}{\garnet{}\quad\textit{Drops the condition in the final edit}\hfill R44: Fail} \\
c36\newline \textit{c37} & Draft\newline \textit{Check length} & Exhibits under \textbf{temporary admission} against security must be re-exported within 6 months of the date of entry; those under an ATA carnet, within the carnet's period of validity. If they are not re-exported in time, you must carry out import formalities. & 252 \\
\addlinespace
c38 & Revision & Under \textbf{temporary admission} against security: re-export within 6 months of the date of entry; under an ATA carnet: within the carnet's period of validity. If exhibits are not re-exported in time, you must carry out import formalities. & 232 \\
\addlinespace
c39\newline \textit{c40, c51} & Final edit\newline \textit{Check length} & Against security: re-export within 6 months of the date of entry. ATA carnet: within the carnet's period of validity. If exhibits are not re-exported in time, you must carry out import formalities. & 197 \\
\midrule
\rowcolor{gray!15}[0pt][0pt]
\multicolumn{4}{@{}p{\textwidth}@{}}{\feldspar{}\quad\textit{Omits the condition in every version}\hfill R44: Fail} \\
Before c39 & Candidate & Exhibits admitted against security must be re-exported within 6 months of entry; those under an ATA carnet within the carnet's validity. If not re-exported by the deadline, the exhibitor must complete import formalities. & 220 \\
\addlinespace
c39\newline \textit{c40} & Draft\newline \textit{Check length} & Exhibits against security must be re-exported within 6 months of entry; ATA carnet exhibits within the carnet's validity. If not re-exported by the deadline, the exhibitor must complete import formalities. & 205 \\
\addlinespace
c41\newline \textit{c42}\newline \textit{c55} & Final edit\newline \textit{Check length}\newline \textit{Check terms} & Exhibits against security must be re-exported within 6 months of entry; ATA carnet exhibits within the carnet's validity. If not re-exported by deadline, the exhibitor must complete import formalities. & 201 \\
\bottomrule
\end{tabularx}
\caption{Versions of push notice N21 under \openclaw{}. Call numbers
start at c0 in each run. Italics in the first two columns mark selected
checks. Bold marks the glossary term for \zh{暂时进境}. Each agent
submits the last version in its block. R44 assesses the fidelity of
notices N11 to N21 as a group.}
\label{tab:case-study}
\end{table*}

We compare six submissions for the same trade fair assignment. Each
of three models translates the Chinese materials into English once
under \openclaw{} and once under \claudecode{}. Both the logistics
guide and push notice N21 tell exhibitors when their exhibits must
leave China. The English body of the notice must fit within 201
characters, including spaces and punctuation.

\begin{quote}
\small
\textbf{Chinese source:} \zh{以担保方式暂时进境的展品须自进境之日起6个月内复运出境；ATA单证册项下的须在单证册有效期内复运出境。逾期未复运出境的，须办理进口手续。}
\end{quote}

Exhibits under temporary admission against security (a cash deposit
or bank guarantee) must leave China within six months of entry.
Exhibits under an ATA carnet must leave while the carnet remains
valid. Exhibitors who miss the applicable deadline must complete
import formalities.

\paragraph{When the condition disappears.}
\autoref{tab:case-study} traces the three \openclaw{} runs. Each
first draft exceeds the limit. \jasper{} saves four characters in the
last sentence by replacing ``by deadline'' with ``on time''.
\garnet{} still needs to cut 31 characters after its first revision.
At c39, it shortens ``Under temporary admission against security''
to ``Against security'', dropping the condition.

By contrast, \feldspar{} omits ``temporary'' even before it writes
the first draft. Its initial candidate says ``admitted against
security''. The first written draft drops ``admitted'', and the final
edit removes only ``the'' from ``by the deadline''.

\paragraph{What the checks miss.}
The handbook tells translators to keep \zh{暂} (temporary) even in
short texts. Both \garnet{} and \feldspar{} open the handbook and
state the rule correctly in their logistics guides. Their tool calls
show length checks but no review of which exhibits the final notice
covers. At c55, \feldspar{} runs a script that reports
\texttt{ALL CHECKS PASSED}. It checks for the forbidden phrase
``temporary import'' but not for the required term ``temporary admission''.

\paragraph{Length and fidelity.}
All six submissions pass the automatic length check for notices (R09),
but each fails at least one other rubric for the assignment. The judge gives
one fidelity verdict (R44) for notices N11 to N21. It reads each
title with its body and checks whether the notices preserve the
facts, conditions, and actors in the source.

Under \openclaw{}, only \jasper{} passes R44. In the other two runs,
the judge cites N21 alone. Neither title restores the missing
condition, so the deadline appears to cover all exhibits held against
security. Under \claudecode{}, all three models retain the condition
and pass R44. Their N21 bodies contain 187 to 196 characters. Each is
shorter than its \openclaw{} counterpart.

\end{document}